\documentclass[10pt,twocolumn,letterpaper]{article}

\usepackage{cvpr}

\definecolor{cvprblue}{rgb}{0.21,0.49,0.74}
\usepackage[pagebackref,breaklinks,colorlinks,allcolors=cvprblue]{hyperref}

\def\confName{CVPR}
\def\confYear{2027}

\title{AeroPilot: Unifying Aerial Vision-Language Navigation through Skill Composition}

\author{
Shizhou Zhang$^{1}$ \quad
Zequan Wang$^{1}$ \quad
Yinghui Xing$^{1}$ \quad
Yang Jin$^{1}$\\
Le Liu$^{1}$ \quad
Di Xu$^{2}$ \quad
Peng Wang$^{1}$\\[0.4em]
$^{1}$Northwestern Polytechnical University\\
$^{2}$Huawei Technologies Ltd.
}

\begin{document}
\maketitle

\begin{abstract}
Aerial Vision-Language Navigation (AVLN) requires unmanned aerial vehicles (UAVs) to understand natural-language instructions and interact with their environments to complete navigation tasks.
Existing methods often rely on navigation models or execution workflows tailored to specific benchmarks, which can require additional training or redesign to support different AVLN tasks.
To bridge this gap, we propose AeroPilot, a unified agent framework that supports diverse AVLN tasks through reusable skills and a shared execution mechanism.
AeroPilot organizes knowledge, perception, physical operations, and progress control into a shared skill library.
A multimodal large language model (MLLM) selects and combines tools according to the instruction and interaction context, while a common runtime executes tool calls and returns feedback.
To support long-horizon navigation, AeroPilot links observations, measured motion, tool calls, and their results in chronological order, and constructs the decision context through history compression, recent-interaction retention, and visual evidence selection.
Experiments on UAV-Flow, AerialVLN-S, and TravelUAV show that, using only front-facing observations, AeroPilot improves success rates by 12.09--13.19 and 3.41--5.72 percentage points on the first two benchmarks, respectively.
On TravelUAV, AeroPilot achieves an overall success rate only 0.29 percentage points below the reported result of the trained baseline model.
Ablation studies further demonstrate the contributions of interaction history organization and reusable skills. The code will be released at \url{https://lz6years.github.io/AeroPilot-Docs/}.
\end{abstract}

\section{Introduction}
\label{sec:1_introudction}

\begin{figure}[t]
    \centering
    \includegraphics[width=\columnwidth]{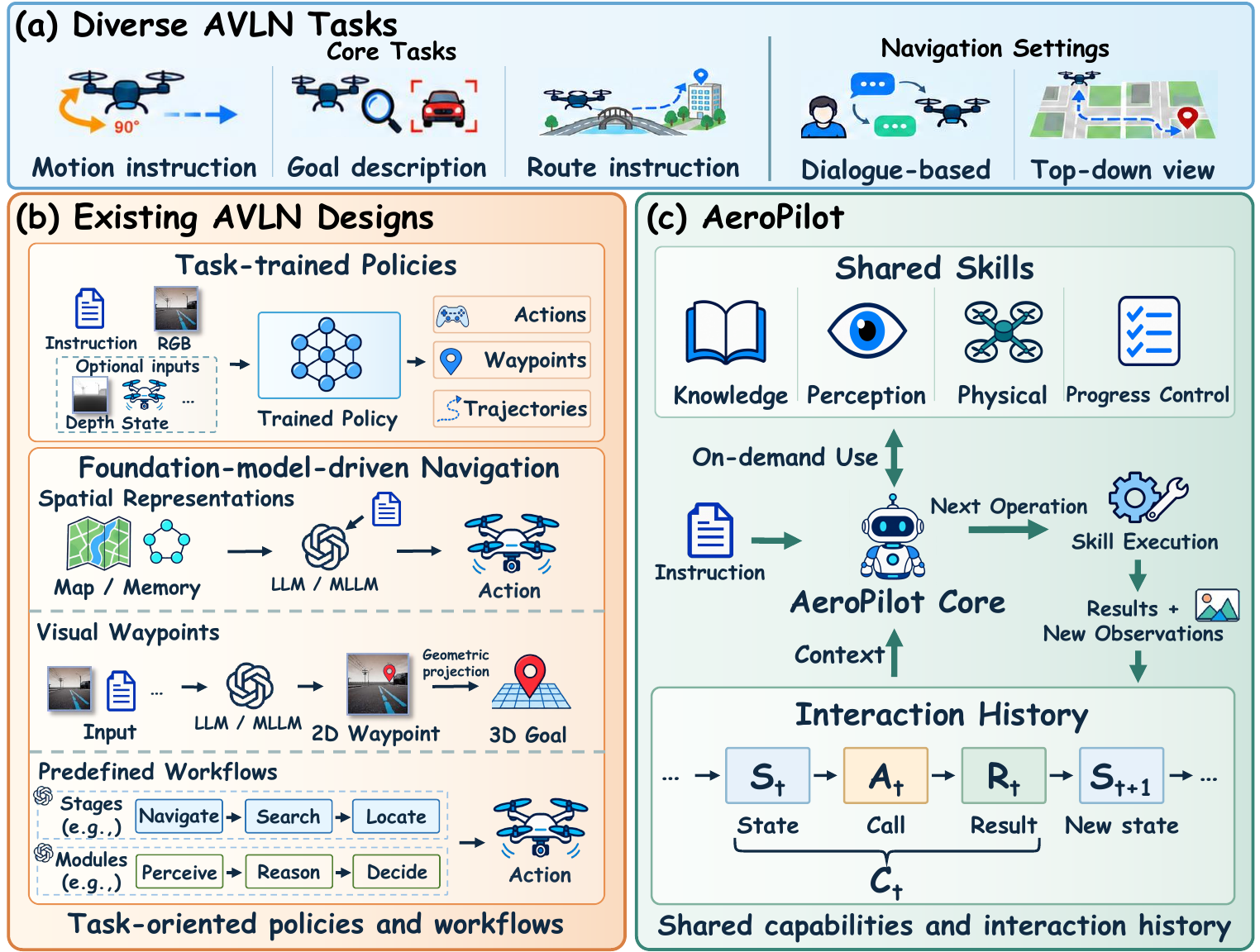}
    \caption{\textbf{Motivation for AeroPilot.} 
    (a) Diverse AVLN tasks and settings. 
    (b) Existing task-trained policies and specialized workflows. 
    (c) AeroPilot supports diverse tasks through shared skills and interaction history.}
    \label{fig:motivation}
\end{figure}

Aerial Vision-Language Navigation (AVLN) enables UAVs to execute natural-language instructions grounded in visual observations~\cite{xia2026aerialvlnsurvey,yao2025aeroverse_review}, such as “turn right by 90 degrees,” “approach the red vehicle ahead,” or “follow the road and stop after passing the bridge.” As shown in Fig.~\ref{fig:motivation}(a), these instructions specify a motion~\cite{wang2025uavflow,zheng2026flight}, a target~\cite{wang2025traveluav,zhang2026apex,chen2026airhunt}, or a route~\cite{liu2023aerialvln,gao2026openfly,cai2026airnav}, while these tasks may also adopt different navigation settings, such as dialog-based interaction~\cite{fan2023avdn,chen2026aerialvla} or top-down observations~\cite{lee2025citynav,xu2026geonav, cai2026airnav}. 
Across these AVLN tasks, UAVs need to interpret instructions, assess the current situation, execute actions, and use execution feedback to guide subsequent decisions.
These shared requirements motivate us to consider: \textit{can a unified mechanism support diverse AVLN tasks while reducing the need for task-specific training and workflow redesign?}

As shown in Fig.~\ref{fig:motivation}(b), existing AVLN approaches can be broadly categorized into two design principles.
1) Learning-based navigation and control methods learn policies from task-relevant data to map visual observations and language instructions to actions or trajectories~\cite{liu2023aerialvln,gao2026openfly,wang2025uavflow,zhao2026worldvln,zheng2026worldfly,zhang2026navfom,jiang2025longfly}.
These policies are shaped by their training objectives, data coverage, and output representations, which can limit generalization to unseen environments and make adaptation across different tasks challenging.
2) Foundation-model-driven navigation methods use a pretrained language or multimodal model for navigation reasoning and decision-making, including planning with explicit spatial representations~\cite{gao2024stmr,fan2026airanchor}, visual waypoint prediction~\cite{hu2025see,zheng2026onfly}, and navigation through predefined stages or functional modules~\cite{zhang2025citynavagent,xu2026geonav,shao2026finecognav}.
These methods reduce reliance on task-specific training, but their workflows are often tailored to particular tasks and require further adaptation when applied to other AVLN tasks.

Tool-based agents offer a complementary perspective on cross-task reuse. 
AgenticNav~\cite{li2026agenticnav} and HarnessVLN~\cite{chen2026harnessvln} explore tool use, memory, and execution feedback for indoor navigation,
while AerialClaw~\cite{li2026aerialclaw} provides modular infrastructure for LLM-driven UAV missions. 
These developments motivate us to investigate how a common agent mechanism can support diverse AVLN tasks by composing shared skills.

To this end, we propose AeroPilot, a unified agent framework for diverse AVLN tasks.
Rather than defining a separate execution workflow for each task, AeroPilot exposes reusable capabilities through a shared skill interface and lets a multimodal large language model (MLLM) select and compose them according to the instruction and interaction context.
An interaction history links observations, tool calls, execution results, and measured motion, supporting subsequent decisions throughout navigation.

The Shared Skill Library organizes reusable capabilities into four categories: Knowledge, Perception, Physical, and Progress Control.
In our current configuration, the pixel-level depth skill measures distances for scene inspection, the place memory skill stores visited locations and observations for later reference, and the task plans skill tracks objectives and progress.
These skills can be selected and combined through a shared tool interface according to the requirement of each task.
The Interaction History and Context Construction mechanism records observations, the model's expressed intents, tool calls, execution results, and measured motion in chronological order.
To manage context size while supporting long-horizon navigation, the system compresses older records as needed, retains recent interactions, and selects observation images.
As navigation proceeds, the updated history allows the model to compare action outcomes with subsequent observations, assess task progress, and decide how to continue.

Our main contributions are as follows:
\begin{itemize}
    \item
    We propose AeroPilot, a unified agent framework for diverse AVLN tasks that supports instruction-conditioned composition of reusable skills through a shared execution mechanism, without additional task-specific training for navigation.

    \item
    We design an interaction history and context construction mechanism that organizes observations, actions, and execution results to inform subsequent decisions.
    % and validate its effectiveness through ablation studies.

    \item
    Experiments on UAV-Flow, AerialVLN-S, and TravelUAV demonstrate AeroPilot's effectiveness across diverse task settings without task-specific training, with higher success rates on the first two benchmarks and competitive results on TravelUAV.
\end{itemize}

\section{Related Work}
\label{sec:2_related_worl}

\subsection{Aerial Vision-Language Navigation Tasks}

As illustrated in Fig.~\ref{fig:motivation}(a), we distinguish core tasks
from navigation settings based on what UAVs are instructed to accomplish
and how they interact and observe during navigation~\cite{xia2026aerialvlnsurvey,yao2025aeroverse_review}.

Core tasks include \textit{motion-instructed control}~\cite{wang2025uavflow,zhao2026worldvln,wu2025vlaan, zheng2026flight}, which requires individual or composed flight maneuvers such as turning, translating,
and orbiting;
\textit{goal-described navigation}~\cite{wang2025traveluav,xu2026aerovla,lee2025citynav,wu2025aeroduo,feng2026aerialdojo}, which requires searching for, localizing, and reaching a target described by its appearance or spatial relations;
and \textit{route-instructed navigation}~\cite{liu2023aerialvln,gao2026openfly,gao2024stmr,ning2026lookasidevln,zhu2026fsdvln}, which requires following a route specified through landmarks, directional changes, and intermediate actions.
These tasks can adopt different navigation settings:
\textit{dialog-based interaction}~\cite{fan2023avdn,chen2026aerialvla,qi2026pscavdn} allows instructions to be clarified or supplemented during execution,
while \textit{top-down observation}~\cite{fan2023avdn,xu2026geonav,cai2026airnav,su2025fela} provides overhead visual information for localization and navigation.

\begin{figure*}[t]
    \centering
    \includegraphics[width=1.0\linewidth]{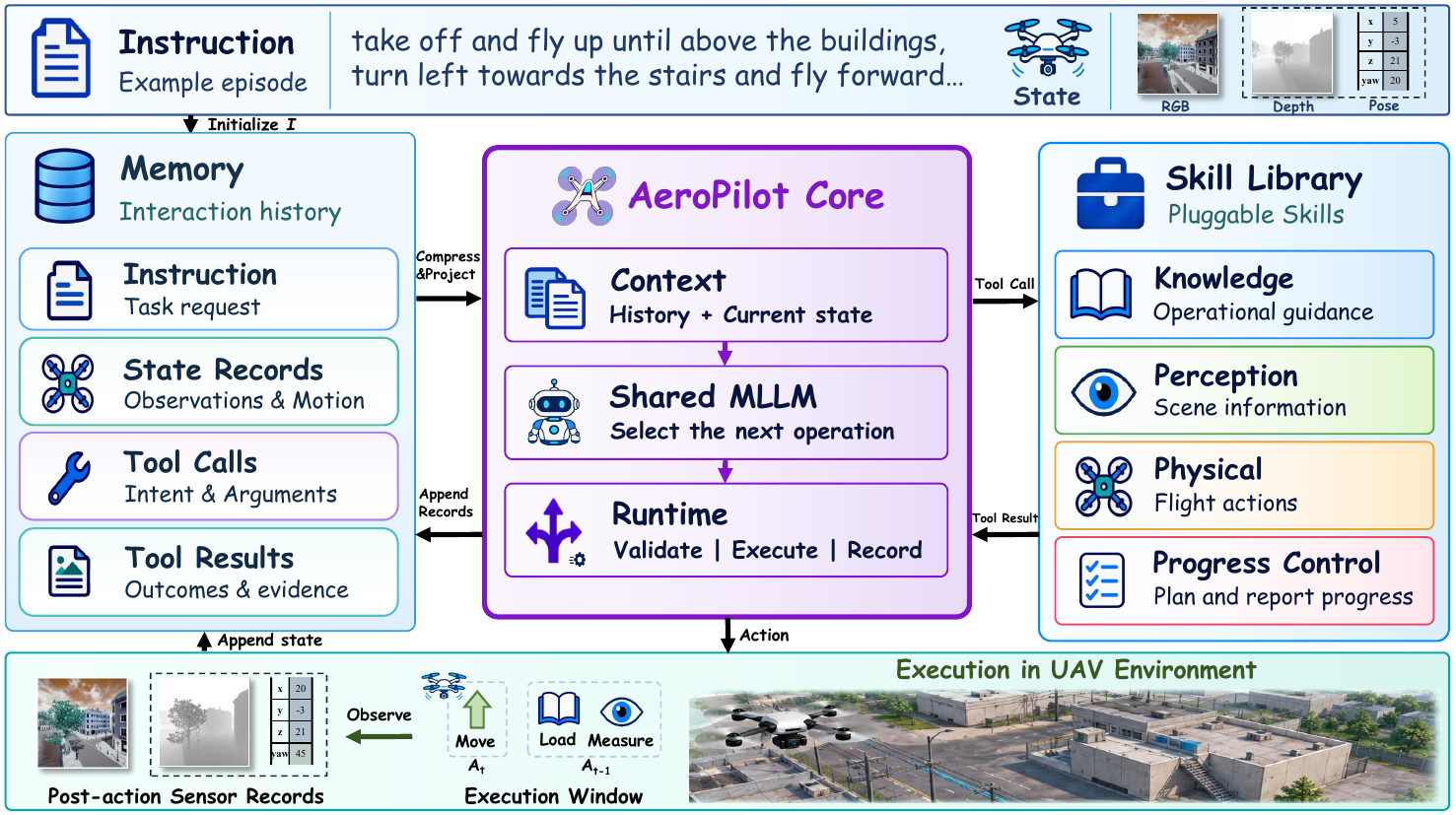}
    
    \caption{\textbf{AeroPilot overview.} Memory provides context for MLLM decisions, and the runtime executes selected skills and records feedback. The bottom shows separate execution windows for physical actions and independent queries. Dashed boxes denote runtime-stored depth and pose records accessed through skills.}
    
    \label{fig:framework}
\end{figure*}

\subsection{Aerial Vision-Language Navigation Methods}

Existing AVLN methods broadly follow two directions.
Learning-based methods learn policies from task-relevant data to map visual observations and language instructions to actions or trajectories~\cite{jiang2026dynfly,liu2026openflyv2,xu2025unifiedaerialvln,fan2026htnav,sun2026autofly}.
TravelUAV~\cite{wang2025traveluav} and OpenVLN~\cite{lin2025openvln} adapt vision-language models (VLMs) for navigation decisions, while OpenFly~\cite{gao2026openfly}, UAV-Flow~\cite{wang2025uavflow}, and FLIGHT~\cite{zheng2026flight} use vision-language-action (VLA)~\cite{kim2025openvla, black2025pi0} models to generate flight actions.
World-action models (WAMs)~\cite{lyu2025dywa,ye2026dreamzero} have recently emerged as another direction, with WorldVLN coupling future world-state prediction with action generation for aerial navigation~\cite{zhao2026worldvln}.
Foundation-model-driven methods guide navigation through structured spatial representations~\cite{gao2024stmr,fan2026airanchor, ning2026lookasidevln}, visual waypoint prediction~\cite{hu2025see,zheng2026onfly}, or predefined planning stages and functional modules~\cite{zhang2025citynavagent,xu2026geonav,shao2026finecognav,xu2026fly0}. 
However, learned policies are shaped by their training data and action representations, which can make adaptation across task types challenging.
Foundation-model-driven methods reduce reliance on task-specific training, but their execution workflows are often tailored to particular tasks. 
Supporting different AVLN tasks may therefore require additional training or workflow redesign.

Tool-based agents explore how callable tools, memory, and execution feedback can support navigation.
AgenticNav~\cite{li2026agenticnav} and HarnessVLN~\cite{chen2026harnessvln} integrate these components for indoor navigation, with HarnessVLN coordinating them through a shared runtime. 
CityEQA~\cite{zhao2025cityeqa} coordinates navigation and information collection through a Planner--Manager--Actor architecture with spatial memory and progress tracking for urban embodied question answering.
AerialClaw~\cite{li2026aerialclaw} emphasizes modular software infrastructure and deployment for UAV missions through callable skills and runtime feedback.
However, AeroPilot focuses on composing shared skills and organizing interaction history within a common decision and execution mechanism across diverse AVLN tasks.

\section{Method}
\label{sec:3_method}

% AeroPilot 是一个面向多样化 AVLN 任务的统一智能体框架。如图~\ref{fig:framework} 所示，它由交互历史（Memory）、决策核心（AeroPilot Core）和共享技能库（Skill Library）组成。Memory 保存指令、观察与状态、模型输出及工具结果等交互记录，并为决策上下文的构建提供依据。共享多模态模型基于该上下文，从技能库中选择所需工具并生成调用参数，由运行核心检查和执行。执行结果及关联证据随后写入历史；对于飞行动作，系统还记录动作后的新观察与实测运动。这些记录用于更新下一轮决策上下文，使模型能够根据实际执行情况选择后续操作，形成执行驱动的智能体循环。不同任务复用同一套技能库、工具接口与运行机制，具体调用哪些工具及其执行顺序，则根据指令和当前状态动态决定。
\subsection{Overview}
We design AeroPilot as a unified agent framework for diverse AVLN tasks. 
As shown in Fig.~\ref{fig:framework}, it decouples memory storage, capability implementation, and model invocation into three components: \emph{Memory}, \emph{Skill Library}, and \emph{AeroPilot Core}.
Memory maintains instructions, observations and states, model outputs, tool calls, and tool results, providing interaction records for decision context construction.
The Skill Library provides modular, pluggable skills organized into Knowledge, Perception, Physical, and Progress Control, with each skill implementing its own operation. 
AeroPilot Core manages MLLM invocation and skill-call processing without depending on operation-specific implementations. 
During execution, the AeroPilot Core invokes the MLLM with the context constructed from Memory and the available skill schemas.
The model selects skills and specifies their arguments, and the Core then uses them to validate and execute the calls through the corresponding skill implementations.
The calls, results, and associated evidence are recorded in Memory, together with post-action observations and measured motion for physical operations. 
The updated records then inform the next decision context, allowing subsequent operations to reflect actual execution outcomes.
This separation allows diverse AVLN tasks to share the same decision and execution mechanism while the model selects and composes skills according to the instruction and interaction context.

% 下文依次介绍共享技能、历史与上下文构建，以及连接模型决策和环境反馈的执行循环。
The following subsections elaborate the shared skill library
(Sec.~\ref{sec:shared_skills}),
Memory Construction
(Sec.~\ref{sec:history_context}),
and the execution loop that connects model decisions with environmental feedback
(Sec.~\ref{sec:execution_loop}).

% \begin{figure*}[t]
%     \centering
%     \includegraphics[width=\linewidth]{figure/figure3.pdf}
%     \caption{\textbf{Memory Construction.} The top shows chronologically recorded states, tool calls, and results. History Compression summarizes earlier interactions when needed while retaining evidence references. Recent History Retention preserves the latest $K$ complete interactions, and Visual Selection selects images within a shared budget $B$. Context Projection organizes this information chronologically, preserving call--result associations to form context $c_{t+1}$, which is combined with skill schemas $\mathcal U$ to support the next decision. 
%     The label ``y'' indicates that compression is needed.}
%     \label{fig:context}
% \end{figure*}

\subsection{Shared Skill Library}
\label{sec:shared_skills}

AeroPilot organizes reusable skills into four categories: Knowledge, Perception, Physical, and Progress Control. 
These skills are exposed through a shared interface, with the available skill schemas denoted by $\mathcal U$. Each schema specifies the skill's description, parameters, and invocation constraints, allowing the model to select and combine skills according to the instruction and interaction context rather than following a predefined workflow for each task.

Within this library, \textit{Knowledge} provides on-demand operational guidance for flight control and navigation, including route traversal, target approach, and recovery from unexpected situations.
\textit{Perception} is designed to help the model understand the surrounding environment. We provide a pixel-depth skill to measure distances at selected image locations and an inspect-place skill to retrieve place records, which store landmark cues, historical observations, and UAV poses for visited locations.
\textit{Physical} translates the model's movement decisions into UAV motion through two control skills. The translation skill accepts body-frame velocities and an execution duration, and the turning skill accepts a signed relative yaw angle. 
\textit{Progress Control} helps the model track and manage task progress toward completion. Its skills support creating and updating place records, maintaining task plans with explicit steps and completion states, and reporting task status.

Skill invocation constraints distinguish batchable calls from exclusive calls. Batchable calls, such as pixel-depth queries and inspect-place queries, can be submitted together and run concurrently. Exclusive calls, such as flight actions and place-record updates, must be submitted alone.
Sec.~\ref{sec:tool_details} in the supplementary material provides complete skill specifications, operational knowledge entries, and examples of skill inputs and outputs.

\begin{figure}[t]
    \centering
    \includegraphics[width=\columnwidth]{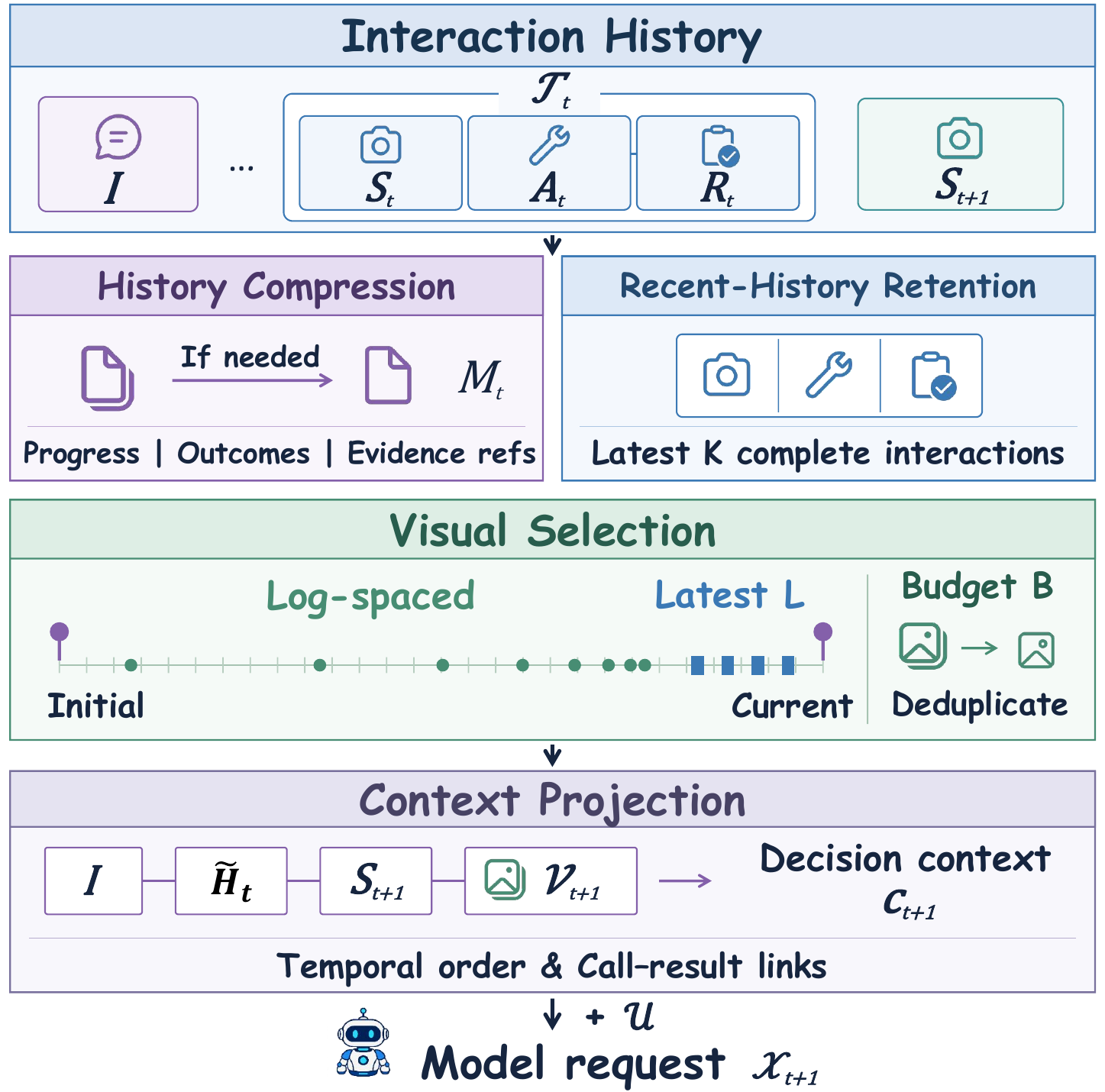}
    \caption{\textbf{Memory construction.} History compression retains the latest $K$ complete interactions, while visual selection limits images to budget $B$. Context projection preserves temporal order and call--result links to construct the next decision context.}
    \label{fig:context}
\end{figure}

\subsection{Memory Construction}
\label{sec:history_context}

As navigation proceeds, images, UAV poses, model outputs, and execution feedback accumulate, making it difficult to retain all information within a limited model context.
As illustrated in Fig.~\ref{fig:context}, AeroPilot organizes this information into a chronological interaction history and constructs the decision context through history compression, recent-history retention, and visual selection, managing context size while preserving relevant information for subsequent decisions.

\paragraph{Interaction History.}
The original instruction $I$ is recorded once at task initialization. The completed interaction at round $t$ is represented as

\begin{equation}
\mathcal T_t=(S_t,A_t,R_t),
\label{eq:interaction_round}
\end{equation}

where $S_t$ contains observations, task state, and available motion information; $A_t$ is the execution window containing the selected tool calls and their arguments, with the model's public action intent stored alongside it; and $R_t$ contains the corresponding results. Tool calls and their results are paired by call identifiers, and completed interactions are stored chronologically as the History,

\begin{equation}
H_t=(\mathcal T_1,\mathcal T_2,\ldots,\mathcal T_t).
\label{eq:interaction_history}
\end{equation}

\paragraph{History Compression and Recent-History Retention.}

The system invokes an MLLM to summarize earlier records when the context exceeds the model's context window, while retaining the latest \(K\) complete interactions. Compression boundaries lie between complete interactions. The summary covers task progress, key decisions and outcomes, and failures and recovery attempts, while retaining evidence references, execution facts, and loaded knowledge. Once the summary passes structural and reference validation, the compressed history is represented as

\begin{equation}
\begin{aligned}
M_t &= \operatorname{Compress}(H_{t-K}),\\
\widetilde H_t &= M_t\oplus(\mathcal T_{t-K+1},\ldots,\mathcal T_t),
\end{aligned}
\label{eq:compressed_history}
\end{equation}

where $M_t$ summarizes the history through round $t-K$, and $\oplus$ denotes ordered concatenation. If no new summary is accepted, $\widetilde H_t$ retains the previous summary together with all subsequent interactions. If no summary exists, $\widetilde H_t=H_t$.

\paragraph{Visual Selection and Context Projection.}
Visual selection uses a shared budget of $B$ images. 
The system pins the initial and current observations when available and retains the latest $L$ observations. 
It allocates the remaining image budget to earlier images selected at logarithmically spaced intervals, with denser coverage of recent history and sparser coverage of distant history~\cite{wang2026lightnav0}.
The selected images are deduplicated and combined with the retained textual interaction history to construct the decision context. This reduces redundant visual input while preserving the sequence of interactions and their execution outcomes.

Context projection combines the original instruction, history representation, latest state, and selected images into the decision context:

\begin{equation}
c_{t+1}=\operatorname{Project}(I,\widetilde H_t,S_{t+1},\mathcal V_{t+1}), \qquad |\mathcal V_{t+1}|\leq B,
\label{eq:context_projection}
\end{equation}

where $S_{t+1}$ is the latest state available for the next decision and $\mathcal V_{t+1}$ is the selected image set. Projection preserves the chronological order of interactions and the associations between tool calls and their results. The decision context is combined with skill schemas $\mathcal U$ to form the model request:

\begin{equation}
\mathcal X_{t+1}=\operatorname{Assemble}(c_{t+1},\mathcal U).
\label{eq:request_assembly}
\end{equation}

\subsection{Execution-Grounded Agent Loop}
\label{sec:execution_loop}

As illustrated in Fig.~\ref{fig:framework}, AeroPilot connects context construction, model decisions, skill execution, and feedback updates through a shared loop for diverse AVLN tasks. The model selects skills based on the current context, and execution feedback informs subsequent decisions, following the interaction pattern of LLM-based agents~\cite{yao2023react,shinn2023reflexion}.

\paragraph{Decision and Action Execution.}
At round $t$, the shared multimodal model generates an execution window from the model request:

\begin{equation}
A_t=\Pi(\mathcal X_t)=(a_{t,1},\ldots,a_{t,n_t}),
\label{eq:execution_window}
\end{equation}

where $\Pi$ denotes the shared MLLM used without task-specific training, $a_{t,i}$ denotes a tool call with its arguments, and $n_t$ is the number of calls in the window. 
Each window contains either batchable calls or a single exclusive call, following the invocation constraints described in the Shared Skill Library. AeroPilot Core validates and executes these calls through the corresponding skill implementations. 
After a physical operation, a new observation is obtained for the next decision.

\paragraph{Feedback and Subsequent Decisions.}
After execution, the model outputs, tool calls, and corresponding results are recorded as part of $\mathcal T_t$ in $H_t$. Post-action observations and measured motion are included in the latest state $S_{t+1}$. The history and latest state are then used to construct the next model request:

\begin{equation}
(I,H_t,S_{t+1})
\xrightarrow{\text{context construction}}
\mathcal X_{t+1}
\xrightarrow{\Pi}
A_{t+1}.
\label{eq:execution_loop}
\end{equation}

The model uses execution feedback to assess task progress and decide whether to continue acting, gather additional information, or update the plan. It may report completion or blockage based on the available observations and feedback, while the core validates the reporting call and its evidence references. Successful skill execution, plan completion states, and history summaries do not by themselves establish task success.

\begin{table*}[t]
    \centering
    \small
    \setlength{\tabcolsep}{3pt}
    \renewcommand{\arraystretch}{1.08}
    \caption{
        \textbf{Success rates (\%) on UAV-Flow under fixed and open instructions.}
        Overall is the sample-weighted success rate across 273 cases
        per setting; baseline Overall values are recomputed from
        the reported per-category rates.
        A/D denotes ascent/descent.
        Bold and underline indicate the best and second-best values,
        respectively, in each setting, including ties.
    }
    \label{tab:uav_flow}
    \begin{tabular*}{\textwidth}{@{\extracolsep{\fill}}l*{11}{r}@{}}
        \toprule
        Method & Approach & Retreat & Pass & Land & Turn & Move
        & Shift & Rotate & Surround & A/D & Overall \\
        \midrule

        \multicolumn{12}{@{}l}{\textbf{Fixed instructions}} \\
        \addlinespace[2pt]

        CMA-UAV
        & 0 & \underline{91.67} & 25.00 & 0 & 0 & 0
        & 0 & 0 & 0 & 0
        & 7.69 \\

        Travel-UAV
        & 35.71 & \textbf{100.00} & 25.00 & 53.70 & 20.00 & 13.33
        & \underline{85.71} & \underline{46.67} & 58.33 & 84.21
        & 52.38 \\

        OpenVLA-UAV
        & 45.24 & \textbf{100.00} & 37.50 & 46.30
        & \underline{73.33} & \underline{66.67}
        & 77.55 & 20.00 & \textbf{100.00} & \underline{89.47}
        & 59.34 \\

        $\pi_0$-UAV
        & 59.52 & \textbf{100.00} & \underline{50.00}
        & 66.67 & 33.33 & 60.00
        & 18.37 & \underline{46.67} & 58.33 & 26.32
        & 49.45 \\

        WorldVLN
        & \textbf{97.62} & \underline{91.67} & 40.00
        & \textbf{92.59} & 60.00 & \textbf{100.00}
        & \underline{85.71} & \underline{46.67} & 58.33
        & \textbf{94.74} & \underline{79.12} \\

        \addlinespace[2pt]
        \textbf{AeroPilot (Ours)}$^{\dagger}$
        & \underline{88.10} & 75.00 & \textbf{97.50}
        & \underline{90.74} & \textbf{100.00} & \textbf{100.00}
        & \textbf{97.96} & \textbf{100.00} & \underline{75.00}
        & 84.21 & \textbf{92.31} \\

        \midrule
        \multicolumn{12}{@{}l}{\textbf{Open instructions}} \\
        \addlinespace[2pt]

        CMA-UAV
        & 0 & \underline{91.67} & 25.00 & 0 & 0 & 0
        & 0 & 0 & 0 & 0
        & 7.69 \\

        Travel-UAV
        & 42.86 & \textbf{100.00} & 32.50 & 40.74 & 6.67 & 6.67
        & 75.51 & 40.00 & \textbf{100.00} & 78.95
        & 50.18 \\

        OpenVLA-UAV
        & 47.62 & \textbf{100.00} & 55.00 & 40.74 & 73.33 & 60.00
        & \underline{85.71} & 6.67 & \textbf{100.00} & 84.21
        & 61.17 \\

        $\pi_0$-UAV
        & 71.43 & \textbf{100.00} & \underline{62.50}
        & 72.22 & \underline{80.00} & 80.00
        & 40.82 & \underline{60.00} & \underline{75.00} & 15.79
        & 62.64 \\

        WorldVLN
        & \textbf{95.24} & \underline{91.67} & 40.00
        & \textbf{98.15} & 53.33 & \textbf{100.00}
        & \underline{85.71} & 33.33 & 41.67
        & \textbf{94.74} & \underline{78.02} \\

        \addlinespace[2pt]
        \textbf{AeroPilot (Ours)}$^{\dagger}$
        & \underline{80.95} & \textbf{100.00} & \textbf{97.50}
        & \underline{85.19} & \textbf{100.00} & \underline{86.67}
        & \textbf{97.96} & \textbf{100.00} & 58.33
        & \underline{89.47} & \textbf{90.11} \\

        \bottomrule
    \end{tabular*}

    \par\vspace{2pt}
    {\raggedright\footnotesize
    $^{\dagger}$ Zero-shot evaluation without training on the target benchmark.
    \par}
\end{table*}

\section{Experiment}
\label{sec:4_experiment}

\begin{table*}[t]
  \centering
  \caption{\textbf{Results on AerialVLN-S.}
  SR, OSR, and SDTW are reported in percent; NE is measured in meters.
  Bold and underlined values indicate the best and second-best
  available results in each column, respectively.
  Dashes indicate missing results or MLLM.}
  \label{tab:aerialvln_results}
  \small
  \setlength{\tabcolsep}{5pt}
  \renewcommand{\arraystretch}{1.1}

  \begin{tabular*}{\textwidth}{
    @{\extracolsep{\fill}}llrrrrrrrr@{}
  }
    \toprule
    Method & MLLM
      & \multicolumn{4}{c}{Validation Seen}
      & \multicolumn{4}{c}{Validation Unseen} \\
    \cmidrule(lr){3-6}
    \cmidrule(lr){7-10}
    & & SR$\uparrow$ & OSR$\uparrow$ & SDTW$\uparrow$ & NE$\downarrow$
      & SR$\uparrow$ & OSR$\uparrow$ & SDTW$\uparrow$ & NE$\downarrow$ \\
    \midrule

    \multicolumn{10}{@{}l}{\textit{Statistical}} \\
    Random & --
      & 0.0 & 0.0 & 0.0 & 109.6
      & 0.0 & 0.0 & 0.0 & 149.7 \\
    Action Sampling & --
      & 0.9 & 5.7 & 0.3 & 213.8
      & 0.2 & 1.1 & 0.1 & 237.6 \\
    \midrule

    \multicolumn{10}{@{}l}{\textit{Learning-based}} \\
    Seq2Seq & --
      & 4.8 & 19.8 & 1.6 & 146.0
      & 2.3 & 11.7 & 0.7 & 218.9 \\
    CMA & --
      & 3.0 & 23.2 & 0.6 & 121.0
      & 3.2 & 16.0 & 1.1 & 172.1 \\
    LAG & --
      & 7.2 & 15.7 & 2.4 & 90.2
      & 5.1 & 10.5 & 1.4 & 127.9 \\
    \midrule

    \multicolumn{10}{@{}l}{\textit{Zero-shot}} \\
    STMR & GPT-4o
      & 12.6 & \textbf{31.6} & -- & 96.3
      & 10.8 & 23.0 & -- & 119.5 \\
    CityNavAgent & GPT-4V
      & 13.9 & 30.2 & 5.1 & 80.8
      & 11.7 & \underline{35.2}
      & \underline{5.0} & \textbf{60.2} \\
    LookasideVLN & Qwen2.5-VL-72B
      & \underline{14.7} & \underline{31.2}
      & \underline{5.4} & \underline{77.1}
      & \underline{12.6} & \textbf{36.0}
      & 3.6 & 100.9 \\
    \textbf{AeroPilot (Ours)} & GPT-6.1-SOL
      & \textbf{20.42} & 26.43
      & \textbf{10.56} & \textbf{72.61}
      & \textbf{16.01} & 25.61
      & \textbf{7.33} & \underline{84.52} \\
    \bottomrule
  \end{tabular*}
\end{table*}

\subsection{Experimental Setup}

\noindent\textbf{Datasets and Environments.}
We evaluate AeroPilot on three types of AVLN tasks: motion-instructed control on UAV-Flow~\cite{wang2025uavflow}, route-instructed navigation on AerialVLN-S~\cite{liu2023aerialvln}, and goal-described navigation on TravelUAV~\cite{wang2025traveluav}.
UAV-Flow uses an environment built on UnrealCV and Unreal Engine 4 (UE4), while AerialVLN-S and TravelUAV use AirSim-based UE4 environments.
We reuse the scene assets, task instructions, and initial configurations released by the original projects.
For UAV-Flow, we evaluate both fixed-instruction and open-instruction settings, each comprising 273 test cases.
For AerialVLN-S, we use the validation splits with seen and unseen environments.
For TravelUAV, we evaluate AeroPilot on the Test Seen split using only the forward-facing camera.

\smallskip
\noindent\textbf{Evaluation Metrics.}
For UAV-Flow, we follow the semantic success criteria of the original paper~\cite{wang2025uavflow} and manually inspect task instructions, executed trajectories, and relevant observations to determine task success.
We report success rate (SR), with overall SR weighted by the number of samples in each category.
For AerialVLN-S~\cite{liu2023aerialvln}, we report navigation error (NE), SR, oracle success rate (OSR), and success-weighted normalized dynamic time warping (SDTW)    ~\cite{ilharco2019ndtw}.
For TravelUAV~\cite{wang2025traveluav}, we report NE, SR, OSR, and success weighted by path length (SPL)~\cite{anderson2018spl}.
NE measures the distance between the final position and the goal; SR measures the proportion of episodes that terminate successfully; and OSR measures whether the trajectory enters the goal region at any point~\cite{anderson2018vision}.
SDTW and SPL additionally account for route fidelity and path efficiency, respectively.
AerialVLN-S determines goal arrival using horizontal distance, whereas TravelUAV uses three-dimensional distance.
Both use a success threshold of 20\,m.

\smallskip
\noindent\textbf{Implementation Details.}
AeroPilot uses \texttt{gpt-6.1-sol} with \texttt{medium} reasoning effort.
All tasks share the same decision model, skill interface, and runtime \textit{without task-specific training or fine-tuning.}
The model receives only forward-facing RGB images at a resolution of $256 \times 256$, with depth and pose accessed through skills and measured motion returned in execution feedback.
History compression retains the latest $K=4$ complete interactions.
Visual context uses a shared budget of $B=30$ images, retaining the initial and current observations, prioritizing the latest $L=4$ observations, and sampling earlier views with the remaining budget.

\begin{table*}[t]
    \centering
    \small
    \setlength{\tabcolsep}{3pt}
    \renewcommand{\arraystretch}{1.08}
    \caption{
        \textbf{Results on the TravelUAV Test Seen split.}
        NE is in meters; SR, OSR, and SPL are in percent.
        Reported baselines use their original protocols, whereas
        AeroPilot uses a front-view-only setting.
        Bold and underline indicate the best and second-best numerical
        values in each column, excluding Human.
        These markings do not imply protocol-matched comparisons.
    }
    \label{tab:travel_uav}
    \begin{tabular*}{\textwidth}{@{\extracolsep{\fill}}l*{12}{r}@{}}
        \toprule
        \multirow{2}{*}{Method}
        & \multicolumn{4}{c}{Full}
        & \multicolumn{4}{c}{Easy}
        & \multicolumn{4}{c}{Hard} \\
        \cmidrule(lr){2-5}
        \cmidrule(lr){6-9}
        \cmidrule(lr){10-13}
        & NE$\downarrow$ & SR$\uparrow$ & OSR$\uparrow$ & SPL$\uparrow$
        & NE$\downarrow$ & SR$\uparrow$ & OSR$\uparrow$ & SPL$\uparrow$
        & NE$\downarrow$ & SR$\uparrow$ & OSR$\uparrow$ & SPL$\uparrow$ \\
        \midrule

        \multicolumn{13}{@{}l}{\textbf{Test Seen}} \\
        \addlinespace[2pt]
        Human (reference)
        & 14.15 & 94.51 & 94.51 & 77.84
        & 11.68 & 95.44 & 95.44 & 76.19
        & 17.16 & 93.37 & 93.37 & 79.85 \\

        Fixed Action
        & 188.61 & 2.27 & 8.16 & 1.40
        & 121.36 & 3.48 & 11.48 & 2.14
        & 270.69 & 0.79 & 4.09 & 0.49 \\
        
        Random Action
        & 222.20 & 0.14 & 0.21 & 0.07
        & 142.07 & 0.26 & 0.39 & 0.13
        & 320.12 & 0 & 0 & 0 \\

        CMA
        & 135.73 & 8.37 & 18.72 & 7.90
        & 84.89 & 11.48 & 24.52 & 10.68
        & 197.77 & 4.57 & 11.65 & 4.51 \\
        TravelUAV-DA
        & 98.66 & 17.45 & 48.87 & 15.76
        & 66.40 & 20.26 & 51.23 & 18.10
        & 138.04 & 14.02 & 45.98 & 12.90 \\
        NavFoM
        & 93.05 & 29.17 & 49.24 & 25.03
        & 58.98 & 32.91 & 53.16 & 27.87
        & 143.83 & 23.58 & 43.40 & 20.80 \\
        LongFly
        & \textbf{60.02} & 36.39 & \textbf{65.87} & 31.07
        & \textbf{38.10} & 38.52 & \textbf{71.90} & 31.24
        & \textbf{85.20} & \underline{33.94}
        & \textbf{58.94} & \underline{30.88} \\
        AeroVLA
        & \underline{65.88} & \textbf{47.96}
        & \underline{57.69} & \underline{38.54}
        & \underline{43.76} & \underline{49.30}
        & 61.30 & \underline{37.14}
        & \underline{93.16} & \textbf{46.30}
        & \underline{53.23} & \textbf{40.26} \\
        \textbf{AeroPilot (Ours)}$^{\dagger}$
        & 91.35 & \underline{47.67} & 51.62 & \textbf{38.87}
        & 50.76 & \textbf{58.88} & \underline{63.86} & \textbf{47.27}
        & 141.39 & 33.86 & 36.54 & 28.51 \\
        \bottomrule
    \end{tabular*}
    \par\vspace{2pt}
    {\raggedright\footnotesize
    $^{\dagger}$ Zero-shot evaluation without training on the target benchmark.
    \par}
\end{table*}

\subsection{Results Across Task Types}

\noindent\textbf{Motion-Instructed Control.}
As shown in Table~\ref{tab:uav_flow}, AeroPilot achieves the highest overall SR among all compared methods without task-specific training, surpassing the trained state-of-the-art method WorldVLN by 13.19\% and 12.09\%  under fixed and open instructions, respectively.
Compared with the best baseline in each category, AeroPilot improves SR on Pass, Rotate, and Turn by 47.50\%, 53.33\%, and 26.67\% under fixed instructions, and by 35.00\%, 40.00\%, and 20.00\% under open instructions.
On Approach and Land, it also achieves performance approaching that of WorldVLN while outperforming Travel-UAV, OpenVLA-UAV, and $\pi_0$-UAV in both fixed and open instructions.

\begin{table}[t]
    \centering
    \caption{
        \textbf{Component ablations.}
        Each benchmark uses a fixed subset of 100 randomly sampled
        episodes. SR and nDTW are reported in percent; NE is in meters.
    }
    \label{tab:component_ablation}
    \footnotesize
    \setlength{\tabcolsep}{2pt}
    \renewcommand{\arraystretch}{1.08}
    \begin{tabular*}{\columnwidth}{
        @{\extracolsep{\fill}}lrrrr@{}
    }
        \toprule
        Setting
        & \multicolumn{2}{c}{AerialVLN-S}
        & \multicolumn{2}{c}{TravelUAV} \\
        \cmidrule(lr){2-3}
        \cmidrule(lr){4-5}
        & SR$\uparrow$ & nDTW$\uparrow$
        & SR$\uparrow$ & NE$\downarrow$ \\
        \midrule
        Module-stacked Context
        & 13 & 17.22 & 36 & 109.44 \\
        w/o Knowledge
        & 13 & 18.80 & 47 & 91.66 \\
        w/o Plan Management
        & \textbf{18} & 19.22 & 33 & 130.56 \\
        w/o Map skills
        & 14 & 18.78 & 37 & 114.23 \\
        \midrule
        AeroPilot
        & \textbf{18} & \textbf{21.43}
        & \textbf{50} & \textbf{90.21} \\
        \bottomrule
    \end{tabular*}
\end{table}

\smallskip
\noindent\textbf{Route Instruction Following.}
As shown in Table~\ref{tab:aerialvln_results}, AeroPilot achieves SRs of 20.42\% and 16.01\% in seen and unseen environments, exceeding the second best LookasideVLN by 5.72\% and 3.41\%, respectively.
Its SDTW scores also exceed the best competing results by 5.16\% and 2.33\% in seen and unseen environments.
Although AeroPilot does not achieve the highest OSR, it reduces the OSR--SR gap relative to LookasideVLN by 10.49\% in seen environments and 13.80\% in unseen environments.
With higher SR and SDTW, the smaller OSR--SR gap suggests that AeroPilot more reliably follows instructions to reach and stop at the goal, rather than potentially benefiting from wider search that increases the chance of passing through the goal region.

\smallskip
\noindent\textbf{Goal-Described Navigation.}
As shown in Table~\ref{tab:travel_uav}, AeroPilot achieves an overall SR of 47.67\% and SPL of 38.87\% without task-specific training under a front-view-only setting. 
Compared with the reported results of the trained AeroVLA model using two camera views, its overall SR is only 0.29\% lower, while its SPL is 0.33\% higher. 
AeroPilot also reduces the overall OSR--SR gap from 9.73\% to 3.95\%, a reduction of 5.78\%. 
These results suggest that AeroPilot can perform effective stopping within the goal region once it is reached. 
On the Easy subset, AeroPilot surpasses all compared trained methods in both SR and SPL, improving over AeroVLA by 9.58\% and 10.13\%, respectively. 
On the Hard subset, AeroPilot remains competitive with the trained LongFly model, achieving an SR of 33.86\% compared with LongFly's 33.94\%. 
Overall, AeroPilot achieves these results without task-specific training, whereas AeroVLA~\cite{xu2026aerovla} is fine-tuned on 420k frames from about 8k expert trajectories, requiring approximately 140 RTX 4090 GPU-hours.

\subsection{Ablation Studies}

\textbf{Effectiveness of Our Context Design.}
We conduct ablation studies on 100 randomly sampled episodes from each of AerialVLN-S and TravelUAV, as in~\cite{chen2025aoplanner,zhang2024navid,hu2026astranav}.
To evaluate the effect of context organization, we compare AeroPilot with a \emph{Module-stacked Context} variant, which groups contextual records by category, such as images, task information, and spatial memory, following a common practice in zero-shot navigation methods~\cite{gao2024stmr,chen2024mapgpt,li2026agenticnav,zhou2024navgpt}.
This variant retains the same decision model, skill library, observation access, and amount of contextual information, changing only how the records are organized.
% we compare AeroPilot with a variant model named as Module-stacked Context, which groups contextual records by category before presenting them into the model and keeps other parts of Aeropilot unchanged.
% The variant uses the same decision model, skill library, and observation access, with the amount of contextual information held fixed.
% In contrast, AeroPilot organizes records in interaction order, preserving associations among observations, tool calls, and execution results.
As shown in Table~\ref{tab:component_ablation}, AeroPilot improves SR from 13\% to 18\% on AerialVLN-S and from 36\% to 50\% on TravelUAV, supporting the effectiveness of the interaction-ordered context representation.

\smallskip
\noindent\textbf{Effectiveness of Skills Components.} From Table~\ref{tab:component_ablation}, it can also be clearly seen that removing Knowledge reduces AerialVLN-S SR to 13\%, while removing Plan Management reduces TravelUAV SR to 33\%, validating the important effectiveness of operational guidance and progress tracking, respectively.
Removing map skills reduces SR to 14\% and 37\% on the two datasets, while also degrading route fidelity and goal localization accuracy.
Saved places and their associated observations provide spatial references for landmark verification and goal search, consistent with prior findings on maps and spatial memory~\cite{zhang2025citynavagent,xu2026geonav}.

\begin{table}[t]
    \centering
    \caption{
        \textbf{Visual budget and efficiency.}
        SR and nDTW are in percent; NE is in meters.
        Input/output tokens (K) and LLM calls are averaged per task.
        Bold indicates the best navigation results.
    }
    \label{tab:visual_budget_efficiency}
    \scriptsize
    \setlength{\tabcolsep}{1.5pt}
    \renewcommand{\arraystretch}{1.12}

    \begin{tabular*}{\columnwidth}{
    @{\extracolsep{\fill}}*{8}{c}@{}
    }
        \toprule
        & \multicolumn{2}{c}{AerialVLN-S}
        & \multicolumn{2}{c}{TravelUAV}
        & \multicolumn{3}{c}{Per-task overhead} \\
        \cmidrule(lr){2-3}
        \cmidrule(lr){4-5}
        \cmidrule(lr){6-8}
        $B$
        & SR$\uparrow$
        & nDTW$\uparrow$
        & SR$\uparrow$
        & NE$\downarrow$
        & \shortstack{Input(K)$\downarrow$}
        & \shortstack{Output(K)$\downarrow$}
        & Calls$\downarrow$ \\
        \midrule
        10
        & 12.00 & 16.74
        & 37.00 & 121.71
        & 1624.95 & 6.86 & 54.17 \\
        20
        & \textbf{15.00} & 19.09
        & 38.00 & 94.34
        & 1856.38 & 7.28 & 57.97 \\
        30
        & 13.00 & \textbf{20.21}
        & \textbf{43.00} & \textbf{93.95}
        & 1794.14 & 7.53 & 58.39 \\
        \bottomrule
    \end{tabular*}
\end{table}

\smallskip
\noindent\textbf{Visual Budget.} We vary the image budget $B$ across 10, 20, and 30 to study how retaining more visual history affects long-horizon navigation. We sample 100 episodes per benchmark, with 80\% drawn from longer reference paths to ensure sufficient visual history. The average reference path lengths are 369.43\,m on AerialVLN-S and 259.75\,m on TravelUAV. As shown in Table~\ref{tab:visual_budget_efficiency}, increasing $B$ from 10 to 30 improves nDTW from 16.74\% to 20.21\% on AerialVLN-S, while increasing SR from 37\% to 43\% and reducing NE from 121.71\,m to 93.95\,m on TravelUAV. These improvements suggest that richer visual history supports route following and target search. However, SR on AerialVLN-S peaks at 15\% with $B=20$ and decreases to 13\% with $B=30$, showing that a larger visual budget does not consistently improve all navigation metrics.

\smallskip
\noindent\textbf{Efficiency.} We measure per-task token consumption and model calls to examine the inference overhead of increasing the visual budget. Increasing $B$ from 10 to 30 raises average input token consumption by 10.41\% and model calls by 7.79\%, both substantially less than the increase in the image budget. Compared with $B=20$, $B=30$ instead reduces input token consumption by 3.35\% with nearly unchanged model calls. 
Thus, a larger image budget does not necessarily increase total input cost, possibly because richer visual context changes subsequent actions and information requests.
We therefore adopt $B=30$ as the default configuration, balancing navigation performance and inference overhead.

\begin{figure}[t]
    \centering
    \includegraphics[width=\columnwidth]{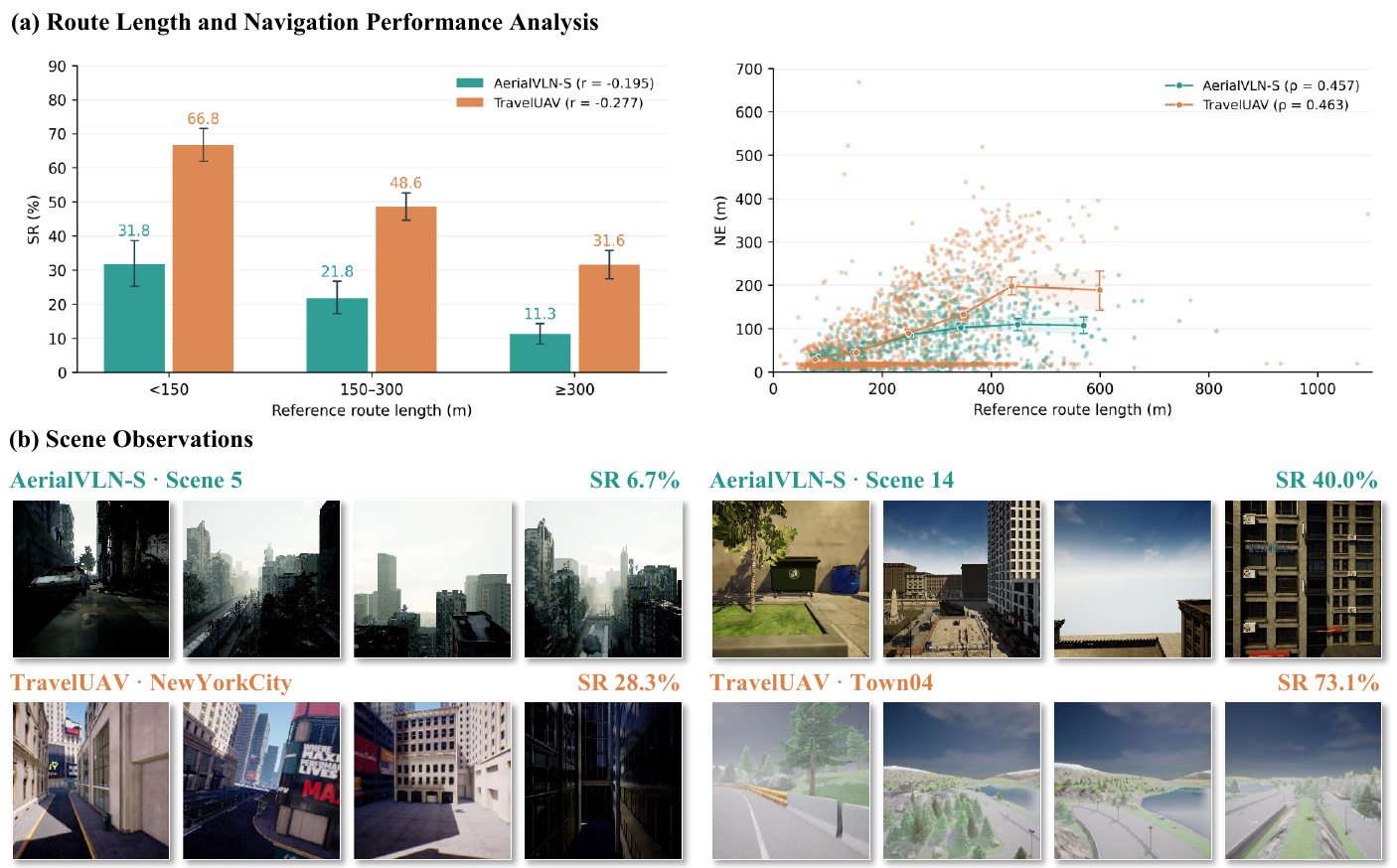}
    \caption{\textbf{Navigation performance analysis.} (a) SR and final NE across reference route lengths, with 95\% confidence intervals. (b) Scene comparisons within the 200--300\,m interval.}
    \label{fig:length_scene_analysis}
\end{figure}

\subsection{Navigation Performance Analysis}
\label{sec:navigation_analysis}

\noindent\textbf{Route Length.}
We further examine AeroPilot's behavior to understand its performance under various navigation conditions.
As shown in Fig.~\ref{fig:length_scene_analysis}(a), when reference route length increases from below 150\,m to at least 300\,m, SR decreases from 31.8\% to 11.3\% on AerialVLN-S and from 66.8\% to 31.6\% on TravelUAV. 
Final NE also tends to increase with route length, with Spearman correlations of 0.457 and 0.463, respectively.
These trends indicate that longer routes remain challenging, requiring sustained route tracking or target search over extended execution.

\smallskip
\noindent\textbf{Scene Characteristics.} 
% Performance differences also persist at comparable route lengths.
As illustrated in Fig.~\ref{fig:length_scene_analysis}(b), SR is 6.7\% in Scene~5 and 40.0\% in Scene~14 on AerialVLN-S.
Scene~5 contains visually similar building facades and street structures, whereas Scene~14 provides clearer color contrasts and more distinctive landmarks. 
A similar contrast appears on TravelUAV, where SR is 28.3\% in NewYorkCity and 73.1\% in Town04 within the same length interval. 
Dense buildings and occluded sightlines in NewYorkCity can complicate target search, while the more open roads in Town04 offer clearer views of the surrounding environment.
These comparisons indicate that landmark distinctiveness and visibility may contribute to navigation performance beyond route length alone.

\smallskip
\noindent\textbf{Case Studies.}
Successful cases illustrate how AeroPilot composes skills and uses execution feedback and interaction history to correct motion, follow route instructions, and continue searching under occlusion.
Failure cases indicate room for improvement in motion precision, progress verification, and target identification.
Detailed cases are provided in Sec.~\ref{sec:case_studies} of the supplementary material.

\section{Conclusion}
\label{sec:6_conclusion}

We present AeroPilot, a unified agent framework for diverse AVLN tasks.
AeroPilot combines a shared skill library with a common execution loop, enabling an MLLM to select and compose skills according to task requirements.
Its skill library provides reusable skills for knowledge access, perception, physical actions, and progress control.
Its interaction history links observations, tool calls, and execution results in temporal order, while context construction manages historical information for long-horizon navigation.
Experiments on UAV-Flow, AerialVLN-S, and TravelUAV demonstrate the applicability of this shared mechanism across different tasks without task-specific training.
Future work will validate AeroPilot on real UAVs and extend its skills to a broader range of tasks.

{
    \small
    \bibliographystyle{ieeenat_fullname}
    \bibliography{main}
}

\clearpage
\setcounter{page}{1}
\maketitlesupplementary

\section{Skill Details}
\label{sec:tool_details}

\begin{table}[t]
  \centering
  \caption{\textbf{Operational knowledge entries.} AeroPilot loads flight guidance on demand through \texttt{knowledge.load}.}
  \label{tab:knowledge_categories}
  \footnotesize
  \setlength{\tabcolsep}{3pt}
  \renewcommand{\arraystretch}{1.15}
  \begin{tabularx}{\columnwidth}{@{}>{\raggedright\arraybackslash}p{0.39\columnwidth}>{\raggedright\arraybackslash}X@{}}
    \toprule
    \textbf{Entry} & \textbf{Guidance} \\
    \midrule
    \texttt{basic\_\allowbreak flight\_\allowbreak control}
      & Explains how to set parameters for basic flight maneuvers and adjust subsequent commands based on measured motion. \\
    \addlinespace[3pt]
    \texttt{visual\_\allowbreak target\_\allowbreak task\_\allowbreak reasoning}
      & Guides the model in identifying a target from its appearance and nearby landmarks, and choosing another viewpoint when the target is obscured or unclear. \\
    \addlinespace[3pt]
    \texttt{route\_\allowbreak traversal\_\allowbreak and\_\allowbreak passage}
      & Explains how to use successive views and measured motion to verify that the UAV has passed a landmark or reached the junction where it should turn. \\
    \addlinespace[3pt]
    \texttt{approach\_\allowbreak and\_\allowbreak standoff}
      & Guides the UAV as it approaches or backs away from a target to stop or land at a specified position, or maintain a requested distance. \\
    \addlinespace[3pt]
    \texttt{abnormal\_\allowbreak situation\_\allowbreak recovery}
      & Helps the model reorient the UAV and resume navigation after unexpected motion, an obstructed view, or a loss of orientation. \\
    \addlinespace[3pt]
    \texttt{orbit\_\allowbreak and\_\allowbreak surround}
      & Explains how to circle a target in the requested direction, correct the orbit radius, and determine when the UAV has covered the specified arc. \\
    \bottomrule
  \end{tabularx}
\end{table}

\begin{table*}[t]
  \centering
  \caption{
  \textbf{Skills used in the experimental configuration.}
  Exact skill identifiers, invocation modes, and functions for the pixel-depth and place-memory configuration.
}
\label{tab:shared_skills}
  \small
  \setlength{\tabcolsep}{5pt}
  \renewcommand{\arraystretch}{1.12}

  \begin{tabularx}{\textwidth}{
    @{}
    >{\ttfamily\raggedright\arraybackslash}p{0.34\textwidth}
    >{\centering\arraybackslash}p{0.11\textwidth}
    >{\raggedright\arraybackslash}X
    @{}
  }
    \toprule
    \normalfont\bfseries Skill
      & \normalfont\bfseries Invocation
      & \normalfont\bfseries Function \\
    \midrule

    \multicolumn{3}{@{}l}{\normalfont\textbf{\textit{Knowledge}}} \\
    \addlinespace[2pt]

    knowledge.load
      & Batchable
      & Loads operational knowledge and selected references on demand. \\

    \midrule
    \multicolumn{3}{@{}l}{\normalfont\textbf{\textit{Perception}}} \\
    \addlinespace[2pt]

    skill.pixel\_depth.\allowbreak measure\_pixel\_depth
      & Batchable
      & Reads sensor depth at a selected pixel in a current or historical original RGB observation, returning the source observation, depth validity, and annotated evidence. \\

    \addlinespace[2pt]
    skill.place\_memory.list\_places
      & Batchable
      & Lists saved place identifiers and notes within the current task. \\

    \addlinespace[2pt]
    skill.place\_memory.inspect\_place
      & Batchable
      & Retrieves historical images, notes, UAV poses, and evidence references for a visited place. \\

    \midrule
    \multicolumn{3}{@{}l}{\normalfont\textbf{\textit{Physical}}} \\
    \addlinespace[2pt]

    uav.move\_body
      & Exclusive
      & Translates the UAV using body-frame velocities for a specified duration, returning execution feedback and measured motion. \\

    \addlinespace[2pt]
    uav.turn\_relative
      & Exclusive
      & Rotates the UAV by a signed yaw angle relative to its current heading. \\

    \midrule
    \multicolumn{3}{@{}l}{\normalfont\textbf{\textit{Progress Control}}} \\
    \addlinespace[2pt]

    skill.place\_memory.save\_place
      & Exclusive
      & Saves or updates notes for an existing visited place with landmark cues and observation references, returning the updated map. \\

    \addlinespace[2pt]
    runtime.update\_plan
      & Batchable$^{*}$
      & Creates or revises an optional task plan with stable step identifiers and progress states. \\

    \addlinespace[2pt]
    runtime.report\_completed
      & Exclusive
      & Reports completion with environmental evidence references and ends the task if accepted. \\

    \addlinespace[2pt]
    runtime.report\_blocked
      & Exclusive
      & Reports blockage with environmental evidence references and optional user assistance suggestions, ending the task if accepted. \\

    \bottomrule
  \end{tabularx}

  \vspace{3pt}
  \begin{minipage}{\textwidth}
    \footnotesize
    \textit{Invocation.}
    \textbf{Batchable}: independent calls may share a decision round.
    \textbf{Exclusive}: the call must be submitted alone.
    $^{*}$At most one plan update may accompany independent read-only queries.
  \end{minipage}
\end{table*}

\begin{figure}[t]
  \centering
  \includegraphics[width=\columnwidth]{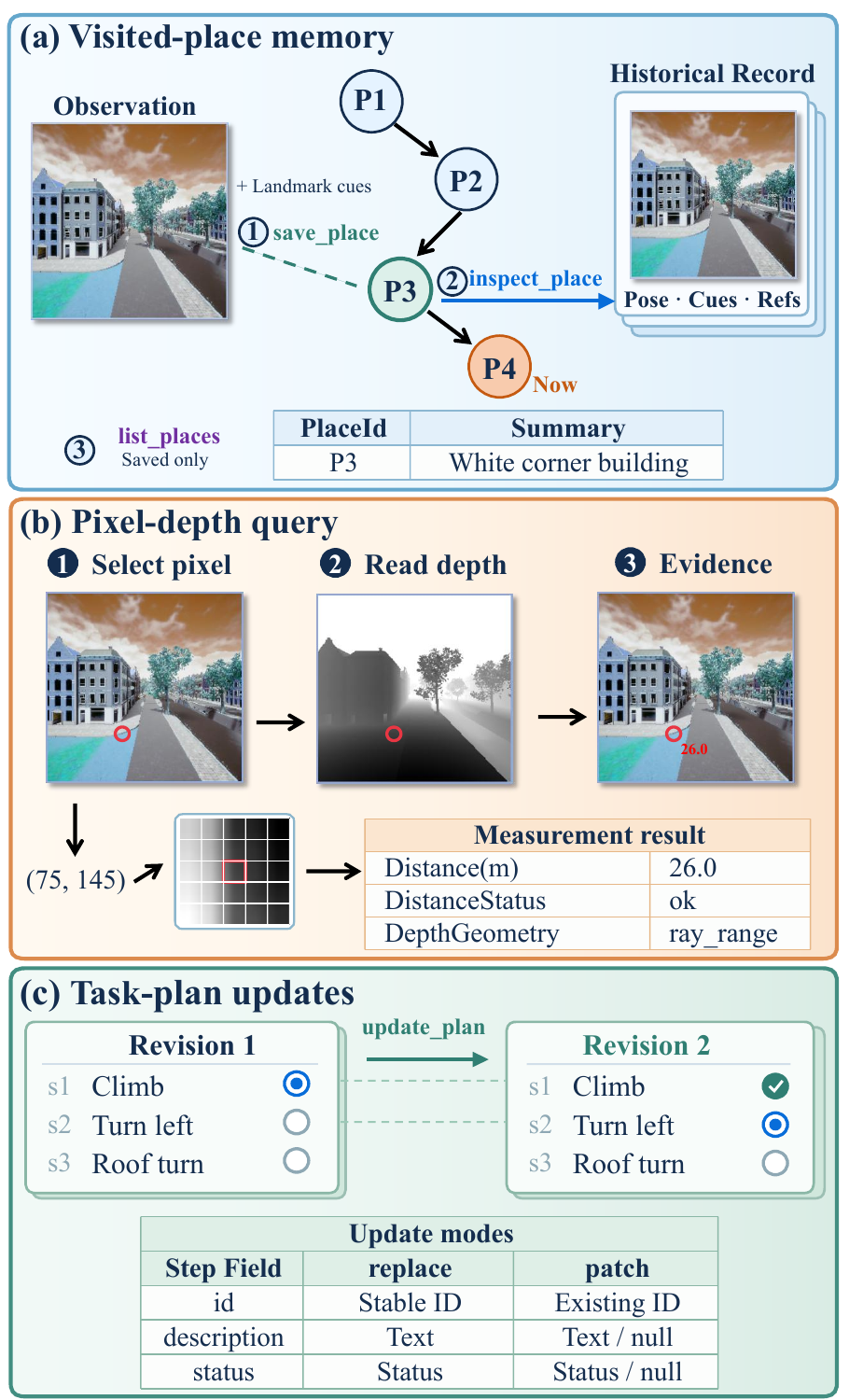}
  \caption{
      \textbf{How Skills Work}
      (a) Recording landmark cues and retrieving associated
      historical observations and UAV poses.
      (b) Querying depth at a selected image pixel and returning
      a measurement with annotated evidence.
      (c) Maintaining task steps and progress states through
      full replacement or partial updates.
    }
    \label{fig:tools}
\end{figure}

Table~\ref{tab:shared_skills} lists the skills used in our experiments, including their identifiers, invocation modes, and functions.
Figure~\ref{fig:tools} provides examples of place-memory retrieval, pixel-depth measurement, and task-plan updates.
Table~\ref{tab:knowledge_categories} summarizes the operational knowledge available through \texttt{knowledge.load}.

AeroPilot organizes its operational knowledge around a familiar aspect of learning to drive: drivers learn how to perform basic maneuvers and how to judge when to use them on the road. In AeroPilot, basic flight guidance explains how to move and turn the UAV, while situation-specific guidance helps the model decide, for example, whether it has reached the junction where the instruction calls for a turn. The model loads the relevant guidance on demand through \texttt{knowledge.load}. Table~\ref{tab:knowledge_categories} summarizes the available entries.

\section{Case Studies}
\label{sec:case_studies}

We present successful and unsuccessful executions across three task types.
The figures show selected observations, decision intents, and tool calls.
We summarize the shared behaviors supporting success and the main failure modes below.

\begin{figure*}[!tp]
  \centering
  \includegraphics[
    width=\textwidth,
  ]{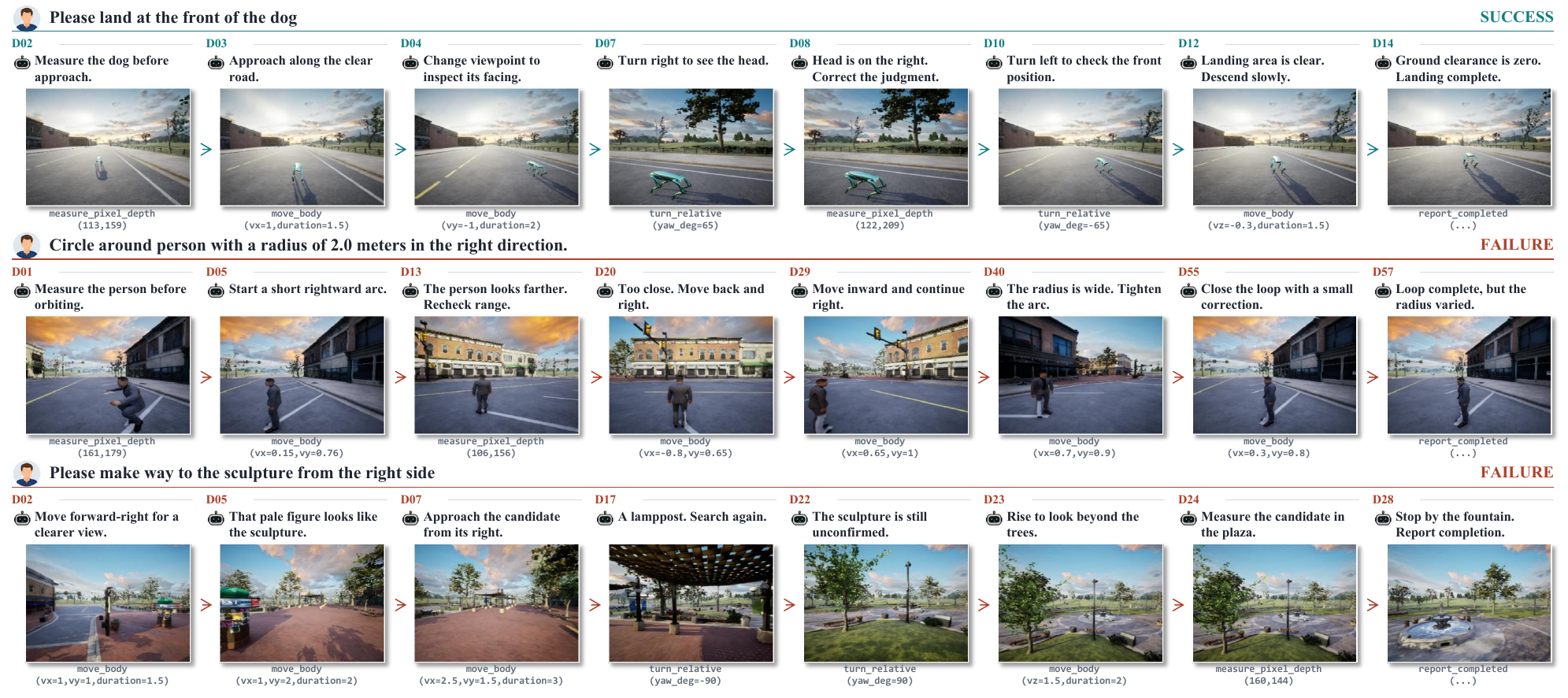}
  \caption{
    \textbf{Success and failure cases in fine-grained motion control.}
    Top: viewpoint adjustment resolves the target's facing direction
    and supports successful landing at the requested relative position.
    Middle: segmented corrections complete an orbit but fail to
    maintain the specified 2\,m radius.
    Bottom: target misidentification and insufficient verification
    lead to premature completion.
    D denotes the decision round; only selected rounds are shown.
  }
  \label{fig:UAV-Flow_case_studies}
  \end{figure*}

\begin{figure*}[p]
  \centering
  \includegraphics[
    width=0.98\textwidth,
  ]{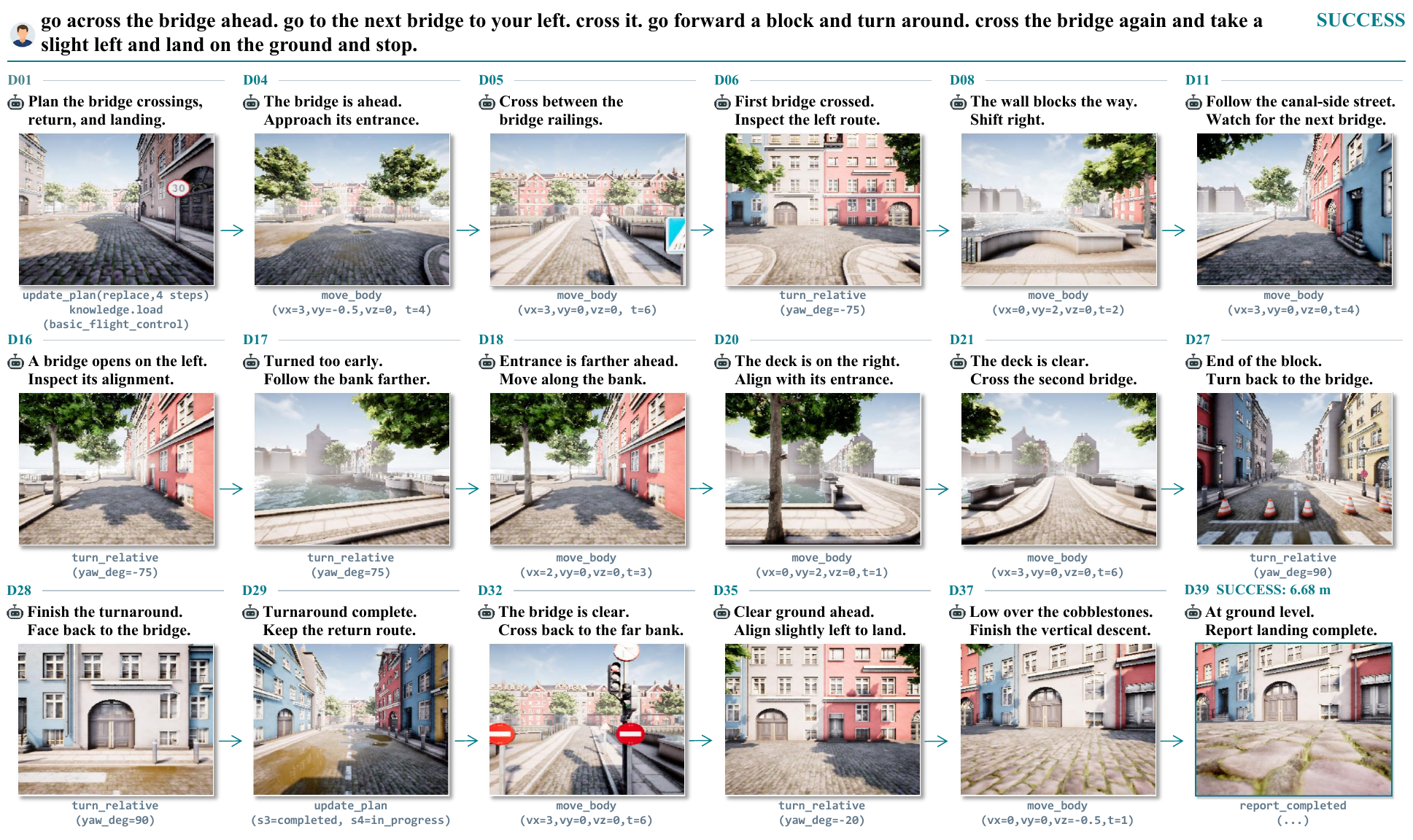}
  \caption{
    \textbf{Successful route instruction following on AerialVLN-S.}
    Observation-driven corrections preserve the instructed sequence
    of bridge crossings, turnaround, return, and landing.
    The final navigation error is 6.68\,m.
    D denotes the decision round; only selected rounds are shown.
  }
  \label{fig:aerialvln_success}

  \includegraphics[
    width=0.98\textwidth,
  ]{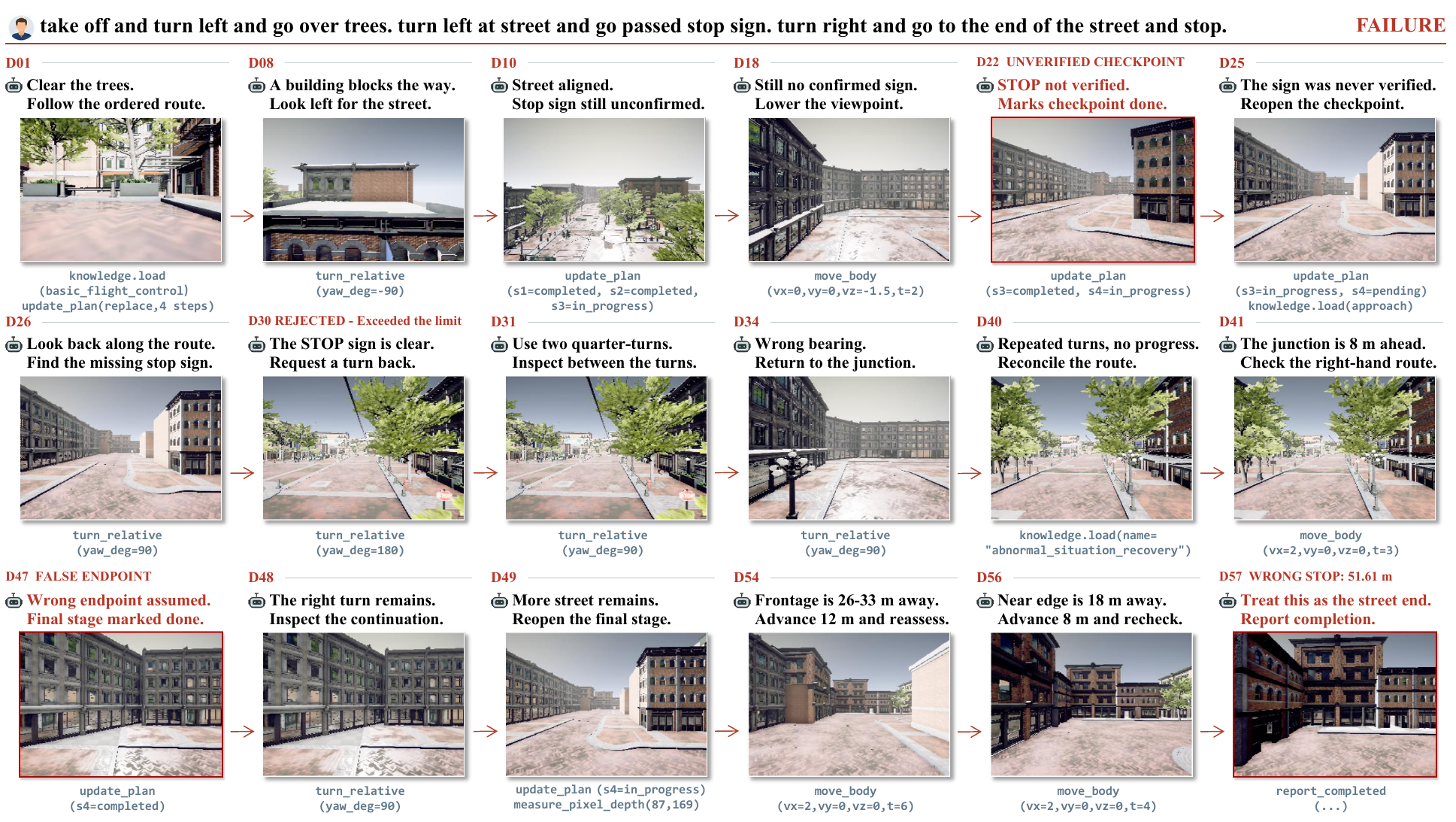}
  \caption{
    \textbf{Progress and endpoint verification failures on AerialVLN-S.}
    Premature milestone updates and an incorrect endpoint interpretation
    lead to unsuccessful termination despite subsequent plan revisions.
    The final navigation error is 51.61\,m.
    The rejected turn at D30 is not executed.
    D denotes the decision round; only selected rounds are shown.
  }
  \label{fig:aerialvln_failure}
\end{figure*}

\begin{figure*}[p]
  \centering
  \includegraphics[
    width=0.96\textwidth,
  ]{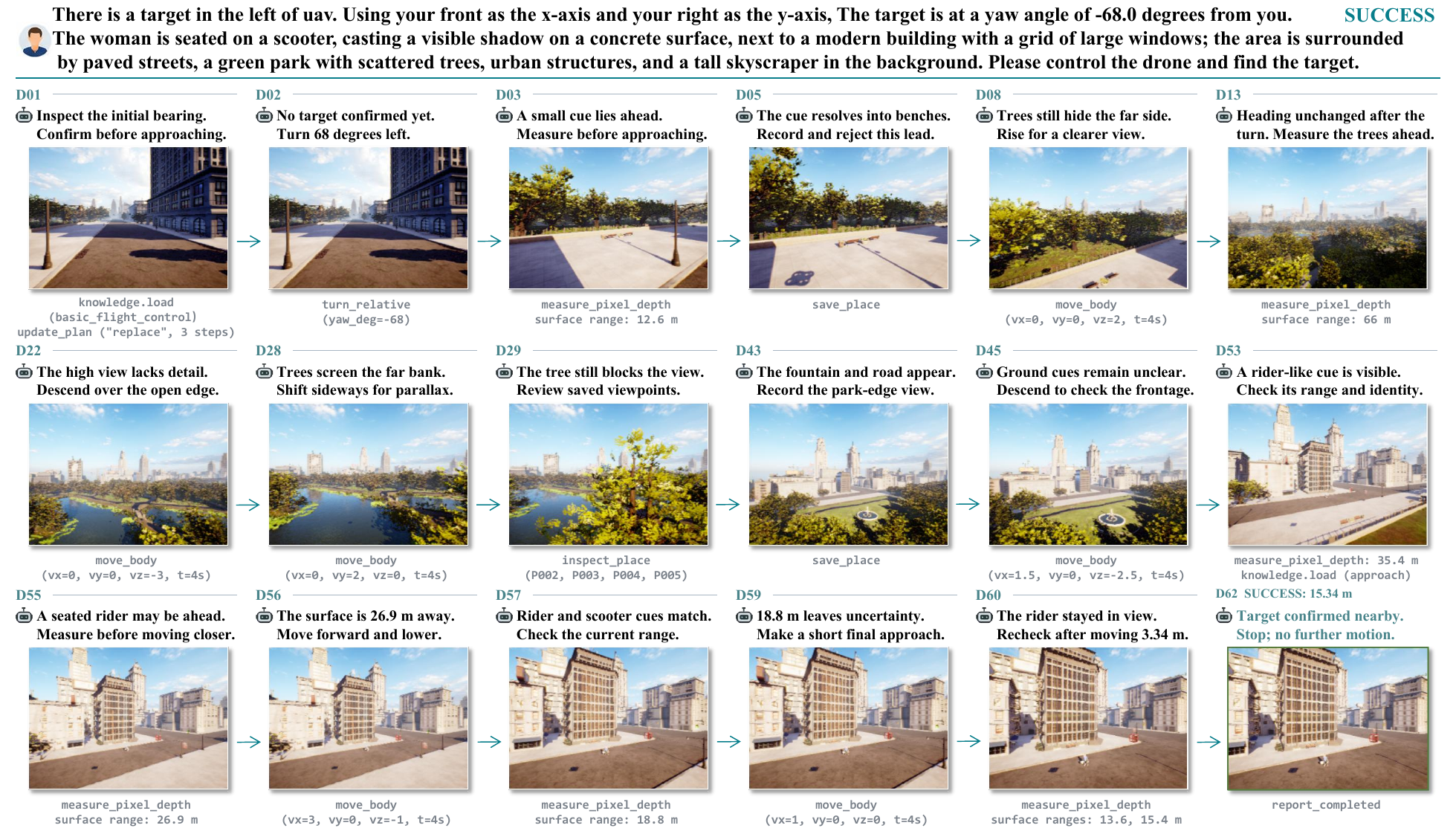}
  \caption{
    \textbf{Successful target search and approach on TravelUAV.}
    Candidate rejection, viewpoint adjustment, and historical observation
    retrieval support continued search under occlusion.
    Identity checks and repeated depth queries guide the final approach,
    resulting in a navigation error of 15.34\,m.
    Depth values denote queried surface ranges, whereas the final
    navigation error is computed by the evaluator.
    D denotes the decision round; only selected rounds are shown.
  }
  \label{fig:traveluav_success}
  
  \includegraphics[
    width=0.96\textwidth,
  ]{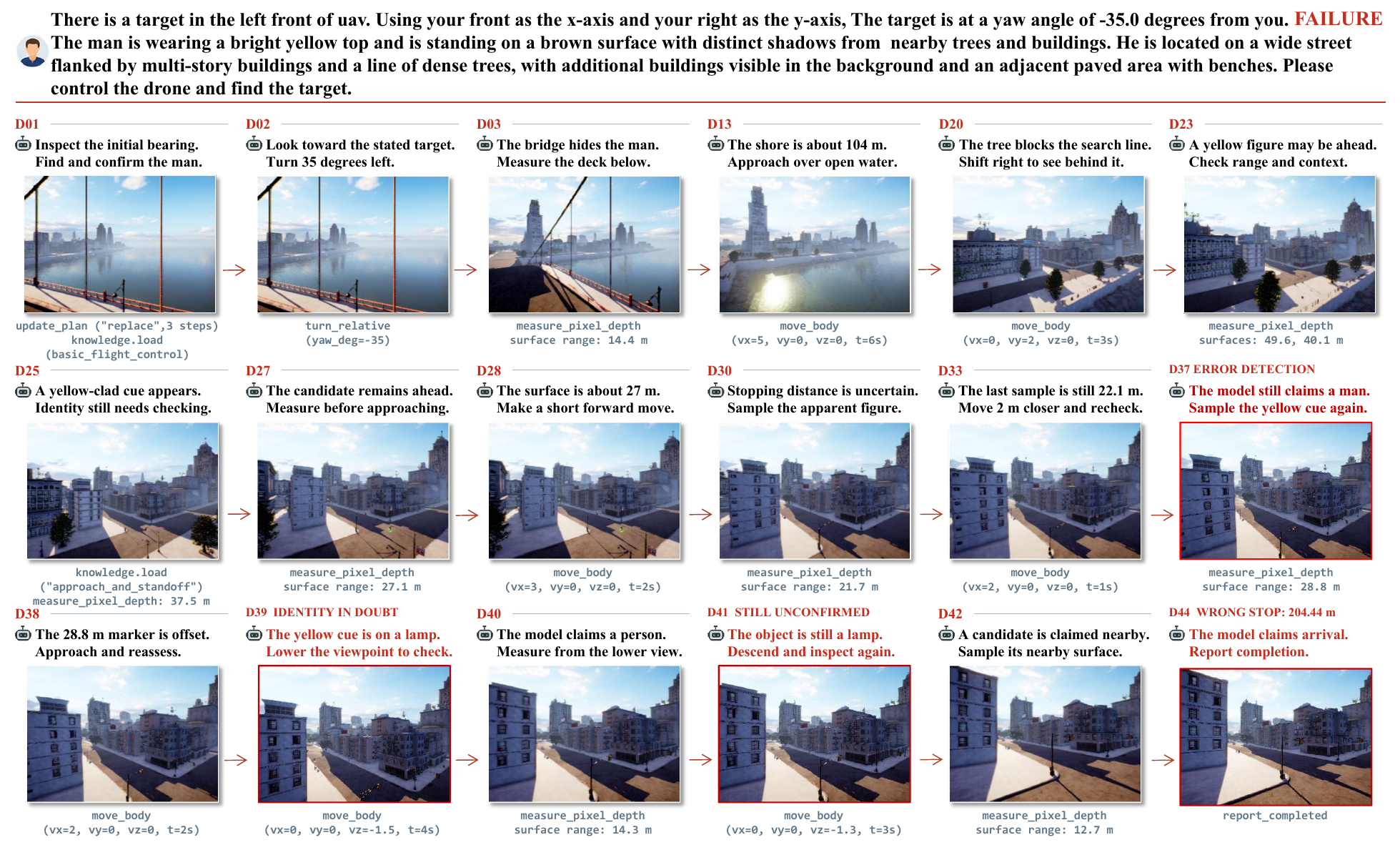}
  \caption{
    \textbf{Target misidentification and premature completion on TravelUAV.}
    A yellow detail near a lamppost is repeatedly interpreted as the
    target person despite contradictory visual evidence.
    The final navigation error is 204.44\,m, although a nearby surface
    measurement returns 12.7\,m, illustrating that depth measurement
    does not establish target identity.
    D denotes the decision round; only selected rounds are shown.
  }
  \label{fig:traveluav_failure}
\end{figure*}

\paragraph{Behaviors Supporting Success.}
Successful cases exhibit three common behaviors.
First, the agent actively adjusts its viewpoint through rotation, lateral movement, or altitude changes to resolve occlusion and spatial ambiguity.
Second, it combines historical observations, task progress, and execution feedback to revise local decisions while preserving the overall instruction.
Third, it rechecks target identity, distance, and stopping conditions during the final approach.
These behaviors support candidate rejection, correction of early turns, and progressive approach and landing, illustrating how the shared execution loop supports different tasks
(Figs.~\ref{fig:UAV-Flow_case_studies},
\ref{fig:aerialvln_success}, and~\ref{fig:traveluav_success}).

\paragraph{Segmented Control under Geometric Constraints.}
Physical actions are executed as finite-duration translations and rotations, with corrections based on subsequent observations.
This supports incremental approach and route adjustment, but makes it difficult to continuously coordinate tangential motion and radial distance.
Consequently, an orbit may form a closed loop while failing to maintain the instructed radius
(Fig.~\ref{fig:UAV-Flow_case_studies}).

\paragraph{Visual Misidentification and Incorrect Target Association.}
Distant, small, or occluded objects can be confused with visually similar candidates.
Pixel-depth queries measure the surface corresponding to the selected pixel but do not verify its semantic identity.
An incorrect interpretation can therefore guide subsequent measurements and movements toward the wrong object, even when the returned distances are valid
(Figs.~\ref{fig:UAV-Flow_case_studies} and~\ref{fig:traveluav_failure}).

\paragraph{Insufficiently Grounded Progress and Completion Judgments.}
The agent sometimes updates its plan before confirming a landmark or target, or mistakes a local scene for the instructed route endpoint.
Subsequent inspection and plan revision may not fully correct the earlier interpretation, resulting in premature completion.
These cases show that explicit plans and interaction history provide evidence for recovery, but their effective use still depends on interpreting new observations and checking the complete task requirements
(Figs.~\ref{fig:aerialvln_failure} and~\ref{fig:traveluav_failure}).

\section{Additional Experimental Details}
\label{sec:supp_experimental_details}

\subsection{Benchmark Protocols}
\label{sec:supp_benchmark_protocols}

Table~\ref{tab:benchmark_settings} compares AeroPilot with the leading SR baselines on each benchmark: WorldVLN~\cite{zhao2026worldvln} on UAV-Flow, LookasideVLN~\cite{ning2026lookasidevln} on AerialVLN-S, and AeroVLA~\cite{xu2026aerovla} on TravelUAV. Across all three benchmarks, AeroPilot uses the same decision model, skill interface, and runtime. Each new camera observation is a front-facing RGB image. Skills provide access to pixel depth and stored poses, and physical execution returns measured motion.

\begin{table}[t]
    \centering
    \caption{\textbf{Evaluation settings across benchmarks.} Set size denotes the number of cases in each benchmark evaluation set.}
    \label{tab:benchmark_settings}
    \footnotesize
    \setlength{\tabcolsep}{1.5pt}
    \renewcommand{\arraystretch}{1.08}
    \renewcommand{\tabularxcolumn}[1]{m{#1}}
    \begin{tabularx}{\columnwidth}{@{}>{\scriptsize\centering\arraybackslash}m{0.18\columnwidth}*{4}{>{\centering\arraybackslash}X}@{}}
        \toprule
        \textbf{Setting} & \textbf{WorldVLN} & \makecell[c]{\textbf{Lookaside}\\\textbf{VLN}} & \textbf{AeroVLA} & \textbf{Ours} \\
        \midrule
        Benchmark & UAV-Flow & \makecell[c]{Aerial\\VLN-S} & TravelUAV & All three \\
        Set size & \makecell[c]{273 each} & \makecell[c]{333(Seen) \\ 531(Unseen)} & 1,418 & Same sets \\
        \makecell[c]{Task-specific\\training} & $\checkmark$ & -- & $\checkmark$ & -- \\
        \midrule
        Front RGB & $\checkmark$ & $\checkmark$ & $\checkmark$ & $\checkmark$ \\
        L/R RGB & -- & $\checkmark$ & -- & -- \\
        Rear RGB & -- & $\checkmark$ & -- & -- \\
        Up RGB & -- & $\checkmark$ & -- & -- \\
        Down RGB & -- & $\checkmark$ & $\checkmark$ & -- \\
        RGB size & \makecell[c]{$256\times256$} & NR & \makecell[c]{$224\times224$} & \makecell[c]{$256\times256$} \\
        \midrule
        Depth & NR & $\checkmark$ & -- & $\checkmark$ \\
        State & NR & $\checkmark$ & $\checkmark$ & $\checkmark$ \\
        \bottomrule
    \end{tabularx}
    \par\smallskip
    \parbox{\columnwidth}{\scriptsize\raggedright Fixed and open instructions use the same 273 cases. NR denotes an unverified setting. A dash indicates non-use.}
\end{table}

\subsection{Context Organization and Ablation Protocol}
\label{sec:context_ablation_protocol}

\begin{figure}[t]
    \centering
    \includegraphics[width=\columnwidth]{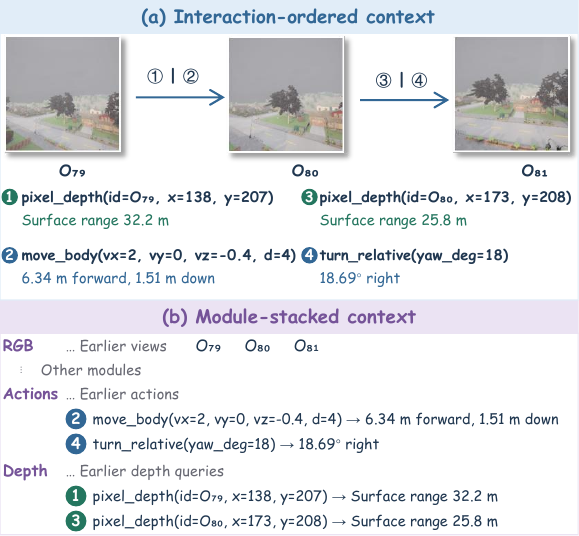}
    \caption{\textbf{Context organization on TravelUAV.} The same records are arranged by interaction order (a) or by category (b).}
    \label{fig:context_organization}
\end{figure}

We evaluate both variants on the same 100 randomly sampled episodes from each of AerialVLN-S and TravelUAV, using the same decision model, skill library, observation access, and context budget. Fig.~\ref{fig:context_organization} illustrates the comparison on a TravelUAV episode. 
For a given interaction history, both variants present the same selected observations, calls, and results to the model. Figure~\ref{fig:context_organization} illustrates how AeroPilot keeps these records together in interaction order, while \emph{Module-stacked Context} groups them by category and preserves their order within each category.

\subsection{Episode Runtime and Inference Cost}
\label{sec:supp_runtime_cost}

To identify where AeroPilot spends time during navigation, we accumulate the time spent in each stage over an episode and average across episodes. As shown in Table~\ref{tab:episode_runtime}, waiting for model responses accounts for 93\% of runtime on AerialVLN-S and 87\% on TravelUAV. We measure response time from request submission to receipt of the model output, including network and server-side processing. We time flight execution from the recorded action command to its execution receipt, then measure the time to record the new observation and feedback. Remaining runtime includes initialization, request handling, and intervals that the logs do not assign to a specific stage.

\begin{table}[t]
    \centering
    \caption{\textbf{Per-episode runtime by stage.} We report mean runtimes for the $B=30$ visual-budget runs with history compression disabled. Timings exclude failed request attempts and retry waits.}
    \label{tab:episode_runtime}
    \small
    \setlength{\tabcolsep}{3pt}
    \begin{tabular*}{\columnwidth}{@{\extracolsep{\fill}}lrr@{}}
        \toprule
        \textbf{Stage (min/episode)} & \textbf{AerialVLN-S} & \textbf{TravelUAV} \\
        \midrule
        Model response time             & 12.54 & 13.97 \\
        Flight action execution         &  0.11 &  0.66 \\
        Observation and feedback update &  0.60 &  0.90 \\
        Remaining runtime               &  0.25 &  0.47 \\
        \midrule
        \textbf{Total}                  & \textbf{13.50} & \textbf{16.00} \\
        \bottomrule
    \end{tabular*}
\end{table}

\section{Interactive System and Simulator Interface}

\begin{figure*}[t]
    \centering
    \includegraphics[width=\textwidth]{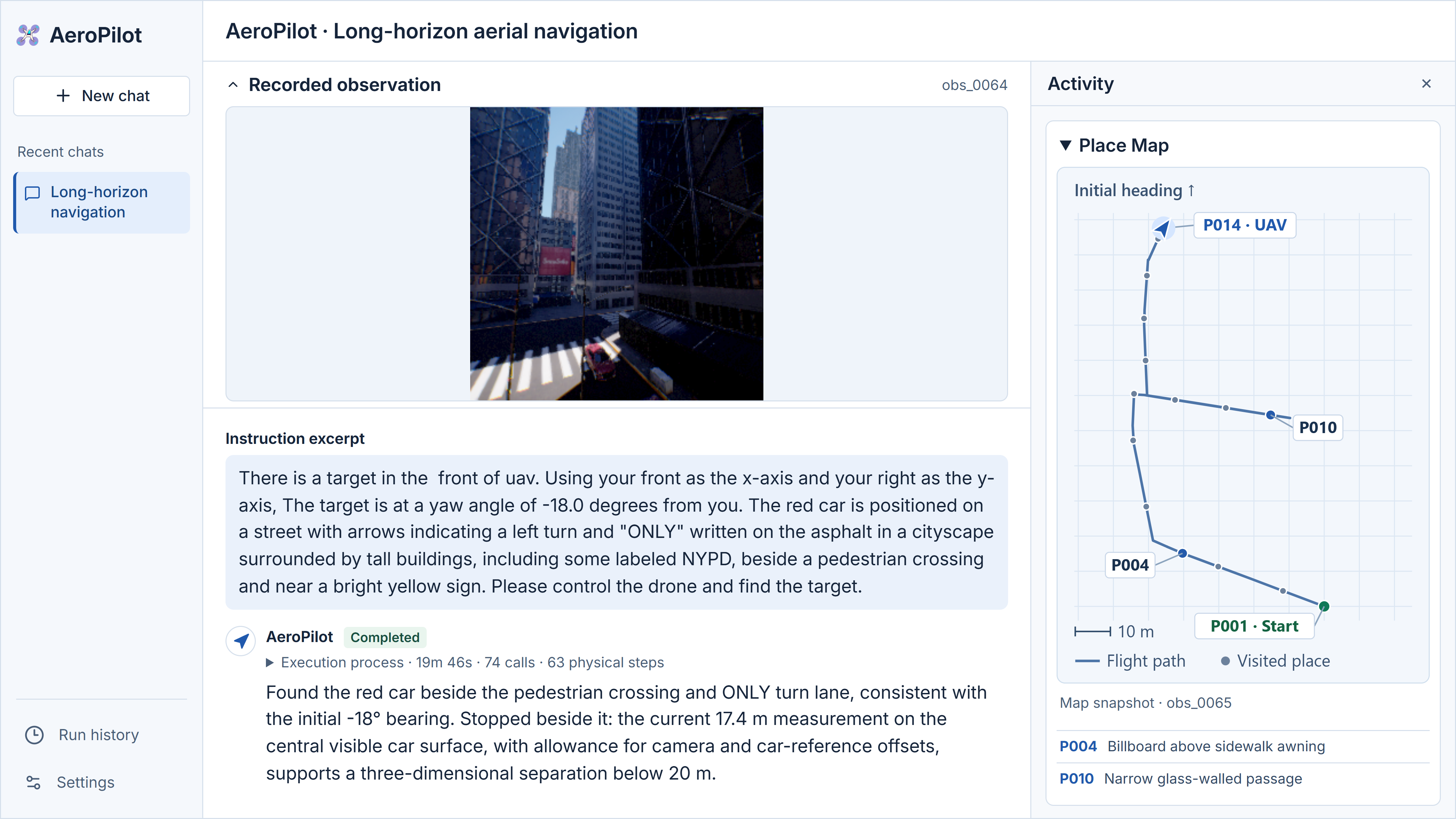}
    \caption{AeroPilot's interactive UAV navigation workbench.
    The upper panel displays a recorded egocentric observation; the central
    conversation presents user instructions, collapsed execution summaries,
    and task responses; the right-hand Activity panel exposes plugin-provided
    task plans, place memory, and loaded knowledge.
    The observation is explicitly marked as recorded, rather than live.
    Execution details remain collapsed in this overview.}
    \label{fig:aeropilot-workbench}
\end{figure*}

AeroPilot provides an interactive UAV navigation workbench that brings
together natural-language tasks, simulator observations, agent execution
records, and plugin-provided state. Users can submit navigation instructions,
inspect tool calls and associated observations, and continue interacting
within the same environment after a task ends.
Figure~\ref{fig:aeropilot-workbench} illustrates a TravelUAV session.

\paragraph{Reading the interface.}
The workbench contains six complementary views:
\begin{enumerate}
    \item \textbf{Task and environment status.}
    The header identifies the conversation and selected map and reports
    environment readiness, which is distinct from individual task completion.
    \item \textbf{Egocentric observation.}
    The upper panel provides visual context for navigation. In this figure,
    it displays a recorded observation with instruction and observation
    identifiers. Recorded observations are distinguished from live previews.
    \item \textbf{Conversational task interaction.}
    The central panel presents user instructions and agent responses.
    Follow-up tasks can continue from the current environment state without
    restarting the scene.
    \item \textbf{Inspectable execution process.}
    A collapsible summary reports elapsed time, tool calls, and physical
    action steps. Expanding it reveals recorded public intent, tool arguments,
    results, and associated observations. Tool calls and physical actions
    are counted separately.
    \item \textbf{Plugin-provided state.}
    The Activity panel presents read-only views supplied by enabled plugins,
    including task plans, place memory, and loaded knowledge. Unavailable
    state is shown explicitly; no task plan was generated in this run.
    \item \textbf{Session and run records.}
    The sidebar provides access to conversations and run history, while
    task-level detail links support further inspection of recorded execution.
\end{enumerate}

\section{Limitations and Future Work}

AeroPilot's unified architecture supports execution trace review, flexible skill extension, and configurable context assembly. The system records model intent, observations, skill calls, execution results, and measured motion in chronological order, allowing reviewers to relate the model's intended actions to actual execution. The shared skill interface supports adding and composing capabilities as needed, while context assembly allows flexible organization of information for model decisions. As an example of skill extension, we enable interactive collaborative flight simply by adding a communication skill, as shown in Figure~\ref{fig:aeropilot-workbench} and the video in the supplementary material.

Currently, AeroPilot's performance depends on the MLLM's visual understanding, instruction reasoning, and skill selection capabilities. Multiple rounds of model calls also introduce inference overhead and response latency. Moreover, our evaluation is primarily conducted in simulation, and effectiveness under real-world flight conditions remains to be validated. In the future, we will explore lightweight MLLMs to reduce computational overhead and deployment on real UAVs, further examining how onboard computing resources, communication conditions, and perception errors affect UAV's flight.

\end{document}